\documentclass{article}
\usepackage[preprint,nonatbib]{neurips_2026}
\usepackage[T1]{fontenc}
\usepackage{fix-cm}

\usepackage{amsmath,amssymb,graphicx,xcolor}
\usepackage[hidelinks]{hyperref}
\hypersetup{pdftitle={What Do MRI Pixels Add to Vestibular Schwannoma Growth Prediction? Paired Tests of Image Content and Growth Labels},pdfsubject={Paired image controls and label sensitivity in MRI-based growth prediction},pdfauthor={May Mei}}
\renewcommand{\arraystretch}{1.17}
\definecolor{ink}{HTML}{075F67}

\newcommand{\capspace}{\vspace{4pt}}
\newcommand{\term}[1]{\textbf{#1}\enspace}

\newcommand{\doiref}[1]{\href{https://doi.org/#1}{\nolinkurl{doi:#1}}}

\newcommand{\authorname}{May Mei}
\title{\fontsize{14.2}{17.5}\selectfont What Do MRI Pixels Add to\\Vestibular Schwannoma Growth Prediction?\\Paired Tests of Image Content and Growth Labels}
\author{\authorname\\[-1pt]\normalfont\small\href{mailto:m.mei@yale.edu}{m.mei@yale.edu}}
\date{}
\begin{document}
\maketitle
\begin{abstract}
A convolutional network can alter a growth forecast with blank inputs. What does MRI add? Given released vestibular schwannoma masks, we fitted separate models for UCSD (115 pretreatment intervals, 63 patients) and MC-RC2 (82 surveillance intervals, 36 patients). Earlier five-fold image model evaluations covered all 99 patients and 73 others later reserved for validation or testing and excluded here. For each growth definition we froze its geometry model, paired four corrections across 20 seeds and scored each fit under all four definitions. Blank crops preserved in-plane boundaries but lost slice count after pooling. Folds covering 54 of 99 patients selected zero updates under shared tuning. Gain was comparator minus MRI Brier loss in thousandths. For interval and annualized growth above 20\%, respectively, gains over blanks were $+0.002$ and $+0.149$ in UCSD and $-0.933$ and $+0.779$ in MC-RC2. Gains over geometry were $-0.541$, $+0.019$, $-0.944$ and $+0.821$ in the same order. All eight conditional 95\% intervals included zero. In an exploratory UCSD subset of 12 patients, second contours changed six of 26 interval labels at 20\%. Reducing follow-up volume by 5\% changed four. Under shared tuning, the same three flips in one fold accounted for both changes in gain over blanks. Neither cohort established a consistent benefit from restoring the MRI crop under this protocol.
\end{abstract}
\section{When can a forecast gain be attributed to the image?}
Does contrast-enhanced T1 MRI add information beyond volume, box dimensions and voxel spacing? Vestibular schwannoma studies have examined segmentation and prediction \cite{yang,wang}, radiomics \cite{ito,texture,sine}, dynamic imaging \cite{dynamic}, segmentation for radiomics \cite{maskstudy}, annual growth \cite{amini} and future shape \cite{chen}. We evaluate forecasts given released contours. Patient splits cannot establish independent segmentation.

\term{What reaches the network?} A blank crop permits a learned risk shift and can encode height and width. Building on studies of imaging shortcuts \cite{welch,scott,tinauer} and training variability \cite{variance,zech,flannery,bosma}, we compare a scalar correction with networks trained on fixed-size blanks, native-size blanks or MRI. We match seeds and minibatches. Restoring the crop can recover through-plane cues along with intensity patterns.

\term{Which labels change?} Endpoint choice affects evaluation \cite{reps}. Growth of 15\% in six months exceeds 20\% annualized but falls short of 20\% interval growth. Contour agreement varies with size \cite{cornelissen}. Reports can differ from volumetry \cite{bathla}, and agreement on volume can exceed agreement on growth after radiosurgery \cite{chung}.

We cross input controls with growth definitions, rescoring fixed predictions and replacing fits in both orders. A label flip changes the paired Brier comparison in proportion to the forecast gap. A second reader's contours reveal which disagreements change the estimated benefit of restoring the crop.

\clearpage\section{Study population and growth definitions}
\subsection{Two longitudinal cohorts}
We studied contrast-enhanced T1 scans and masks from two public vestibular schwannoma collections, UCSD-VS-Longitudinal (191 patients) and Vestibular-Schwannoma-MC-RC 2 (190 patients, MC-RC2) \cite{ucsd,mc2}. We paired adjacent scans and fitted each cohort separately. We used the released masks throughout. We did not train a segmenter.

UCSD required both visits to be marked pretreatment. We used all 115 eligible, unreserved intervals from 63 patients, restoring three pairs whose exclusion we could not reproduce. We retained version 1 eligibility, folds and elapsed days. Version 2 identifies one pathology-confirmed mimic contributing two intervals. These remain in the original cohort analysis and do not enter the dual-reader subset (Section~\ref{sec:reader}). Median follow-up was 370 days (quartiles 204.5, 580, range 18--1,489).

MC-RC2 preserves within-patient scan intervals \cite{mc2}. We could not verify an identical offset for treatment dates. We required surveillance and no recorded treatment indicators at every visit before reserving patients, constructing folds and refitting every model (Appendix~\ref{sec:surveillance}). Clinical and scan adjacency, grid and both-visit mask checks left 82 unreserved intervals in 36 patients. Selection depends on later care and imaging. Median follow-up was 543 days (quartiles 375.25, 760.75, range 9--2,116). Both cohorts, including all reserves, had informed development (Appendices~\ref{sec:history} and~\ref{sec:prior}).

\subsection{Interval growth and annualized growth}
Let $q=V_1/V_0-1$ be the fractional change from the starting to follow-up mask volume and $t=d/365.25$ the time in years for $d$ days. At each cutoff $c\in\{0.20,0.10\}$ we label the same scan pair in two ways,
\begin{equation}
 Y_{\mathrm{interval},c}=\mathbf{1}\{q>c\},\qquad
 Y_{\mathrm{annualized},c}=\mathbf{1}\{q/t>c\}=\mathbf{1}\{q>ct\}.
\end{equation}
Interval growth asks how much the tumor grew between scans. Annualized growth divides that change by elapsed years without compounding. It describes the observed interval. The labels differ exactly when $\min(c,ct)< q\leq\max(c,ct)$.

\term{Why 20\%?} Lee et al.\ counted 18 studies using a 20\% volume change and 11 using 10\% \cite{lee}. Wang et al.\ predicted a $\geq$20\% increase by first follow-up \cite{wang}. Marinelli et al.\ used $\geq$20\% relative to a reference scan and separately divided percentage change by elapsed years \cite{marinelli}. Schnurman et al.\ classified tumors growing by $>$20\% per year \cite{schnurman}. We apply strict cutoffs to adjacent scans. We emphasize 20\% based on these precedents and the observed disagreements (20 at 20\%, 16 at 10\%). This emphasis arose during development. All four outcomes enter the shared tuning rule equally.

\begin{figure}[!ht]
\centering
\includegraphics[width=\linewidth]{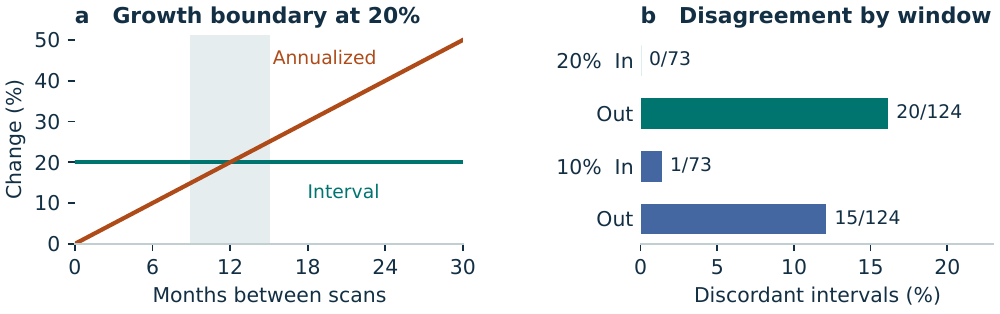}
\caption{Growth boundaries and discordant labels inside (In) and outside (Out) 9--15 months. Shading marks this window. Counts pool cohorts. All 20 disagreements at the 20\% threshold occurred outside this window.}
\label{fig:time}
\end{figure}

\term{Why explore 10\%?} An earlier MC-RC2 study used $>$10\% growth between the first two scans at least six months apart \cite{sine}. We also tested $>$10\% per year for sensitivity. Over three months the 20\% and 10\% annualized rules require measured increases of just over 5\% and 2.5\%, respectively. Both may be sensitive to contour variation, especially in small tumors \cite{cornelissen}.
\clearpage\section{What information reaches each model?}
\subsection{Starting risks and a calibration control}
We hold out one of three patient folds per cohort and alternate the others for inner fitting and validation. Each patient's weight is equal, split across their intervals. Each outcome has its own model.

\term{Prevalence, volume and geometry.} The constant risk is the mean of training patients' event fractions. The volume model is logistic regression on $\log V_0$. Geometry adds the logs of three voxel spacings and three physical bounding-box lengths. Patient-weighted standardization and ridge fitting leave the intercept free (Appendix~\ref{sec:classes}). Within each fitting subset, leave-one-patient-out Brier loss averaged over the four outcomes selects the penalty $\lambda\in\{0.1,0.3,1,3,10\}$ for the six added terms. We repeat selection when fitting geometry on all outer training patients.

\term{Cross-fitted intercept.} Each outer training patient receives a geometry logit $g^{\rm cf}$ from the opposite inner fold, including preprocessing and penalty selection. We find the shift $\alpha$ making the patient-weighted mean of $\sigma(g^{\rm cf}+\alpha)-Y$ zero, where $\sigma$ is logistic \cite{update}. This separate comparator applies $\alpha$ to the refitted geometry logit $g$ on held-out patients regardless of the stopping rule.

\subsection{Four corrections to the same frozen geometry logit}
Each arm estimates $p=\sigma(g+f)$, starting at $f=0$. Geometry predictions, patients and batches are paired. Geometry enters only through addition to the output. No CNN receives its seven features as a separate input.

\term{Scalar.} We learn one common logit shift $f=a$ by minibatch updates on the fitting patients.

\term{Fixed zeros.} The CNN always receives four $32\times32$ zero slices with all pixels valid. This constant input multiplies the geometry odds by one factor per fitted model.

\term{Native zeros.} The blank has the same array shape and valid in-plane rectangle as the MRI crop, including surrounding tissue and excluding padding. Boundaries can convey height and width. Identical blank slices give identical features. With $D$ slices, both numerator and denominator of each pooled moment scale by $D$, so the correction loses slice count in exact arithmetic.

\term{MRI.} We use all slices of the starting box at native orientation, resolution and intensity. Slice variation can convey through-plane extent. Both native-size arms pad height and width to multiples of four (Appendix~\ref{sec:reconstruction}).

\subsection{Network and optimization}
All CNNs share three bias-free $3\times3$ convolutions across slices (16/32/64 channels, strides 1/2/2), masked four-group normalization \cite{wu} and SiLU. Pooled channel means and variances discard slice order. A 32-unit SiLU layer with random bias feeds a linear output with zero initial weights and fixed zero bias. This hidden bias allows an update even on blank inputs. Appendix~\ref{sec:network} derives the first update.

All arms use AdamW ($3\times10^{-4}$ learning rate, $10^{-3}$ decay, $\beta=(0.9,0.999)$, $\epsilon=10^{-8}$, Appendix~\ref{sec:repro}). We sample four distinct intervals uniformly per step, weighting cross-entropy plus $\gamma f^2/2$ by $M/(n\cdot m_i)$ for patient $i$ with $m_i$ intervals among $M$ intervals from $n$ fitting patients. This gives equal expected weight per patient.

\term{Why zero is a meaningful reference.} Let $g^*$ be the logits at the exact geometry optimum and $w_{ij}=1/(n\cdot m_i)$. For a constant shift $c$, the penalized fitting loss satisfies
\begin{equation}
 \label{eq:shift}
 L'(0)=\sum_{ij}w_{ij}\{\sigma(g^*_{ij})-Y_{ij}\}=0,\qquad
 L''(c)=\sum_{ij}w_{ij}\sigma'(g^*_{ij}+c)+\gamma>0 .
\end{equation}
The free intercept makes zero the unique optimal shift for $g^*$. In computation the absolute intercept score is below $10^{-10}$ before conversion to float32. This bounds the score residual alone. Cross-fitting uses different logits.
\clearpage\section{Paired training and evaluation}
\subsection{Three rules for training the correction}
We split by patient. For a given outer test fold, the other two folds exchange training and validation roles. We train each correction on its own outcome. The four outcomes share a stopping and penalty decision. We use the same seeds (100, 211, 337 and 1001 through 1017) across folds, outcomes and arms. The first three were used in development. Within each split the CNNs share initial weights for each seed. Every arm sees the same batches in the same order.

\term{Shared.} Choose geometry alone (step zero) or 16, 32, 64, 128, 192 or 256 updates with $\gamma$ of 0 or 0.5. Average inner Brier losses first within patient, then equally over patients, outcomes, seeds and arms. Prefer fewer updates and then stronger regularization on ties. Refit on the combined outer training set. At step zero all four methods inherit exactly the same geometry prediction. This rule keeps training conditions matched, while allowing every control to influence the choice used for MRI. It evaluates a common operating point. Each arm's best attainable performance is a separate question.

\term{Positive.} Remove only step zero and select again from the same validation losses. This isolates the effect of requiring an update under shared selection. We reuse predictions whenever settings agree.

\term{Uniform 256.} Set every outer fit to 256 updates with $\gamma=0.5$. We chose this diagnostic after examining earlier runs and subsequently added the positive-only rule. Both are exploratory. The 256-update cap applies to each fit. All observed positive outer choices used the same penalty.

\begin{table}[!ht]
\caption{Outer test sets and training choices, in updates/$\gamma$. Retained is the percentage of seed resamples returning the original shared choice with validation patients fixed.}
\label{tab:settings}
\centering\capspace
\fontsize{9}{10.0}\selectfont\renewcommand{\arraystretch}{1.16}\setlength{\tabcolsep}{2pt}
\begin{tabular*}{\linewidth}{@{\extracolsep{\fill}}llrrrrrr@{}}
\hline
Cohort & Fold & Patients & Pairs & $\lambda$ & Shared & Positive & Retained\\\hline
UCSD & 0 & 21 & 42 & 10 & 0 & 16/0.5 & 69.91\%\\
UCSD & 1 & 21 & 36 & 1 & 256/0.5 & 256/0.5 & 55.07\%\\
UCSD & 2 & 21 & 37 & 0.3 & 0 & 16/0.5 & 93.00\%\\
MC-RC2 & 0 & 13 & 29 & 10 & 256/0.5 & 256/0.5 & 99.23\%\\
MC-RC2 & 1 & 12 & 31 & 0.1 & 0 & 16/0.5 & 29.98\%\\
MC-RC2 & 2 & 11 & 22 & 10 & 256/0.5 & 256/0.5 & 97.80\%\\

\hline
\end{tabular*}
\end{table}

\term{Pairing.} In every inner and outer fit, all four corrections train on frozen, in-sample geometry logits. The same geometry fit supplies validation logits in an inner split or test logits in an outer split. Only the intercept comparator uses cross-fitted logits. We score every test patient, including those in zero-update folds.

\subsection{What the gain measures}
Let $m_i$ count intervals for patient $i$ among $N$ patients across the three test folds in one cohort. For $S=20$ seeds we evaluate Brier loss, a proper scoring rule \cite{gneiting},
\begin{equation}
 B_k=\frac{1}{NS}\sum_{i=1}^N\sum_{s=1}^S\frac{1}{m_i}
 \sum_{j=1}^{m_i}(p_{k,ijs}-Y_{ij})^2,\qquad
 H=1{,}000(B_{\rm native}-B_{\rm MRI}).
\end{equation}
Positive $H$ favors MRI. Replacing native blanks with geometry, volume alone or training prevalence gives $G$, $U$ or $P$, respectively. This weights a random eligible patient, then a random eligible interval for that patient, averaging single runs over seeds.

We independently resample patients within each fold and whole seed indices across folds, using the same draws for all methods, outcomes and training rules. Brackets give the 2.5th and 97.5th percentiles of 10,000 paired draws for the primary cohorts. These descriptive intervals condition on fitted models, folds and choices. They omit refitting, selection uncertainty and prior exploration. Overlapping training sets and reuse of seeds for tuning limit coverage claims. No multiplicity adjustment was made.
\clearpage\section{How much did restoring pixels change prediction?}
\subsection{Shared selection left many predictions unchanged}
Only one UCSD fold and two MC-RC2 folds selected a nonzero correction. Thus 42 of 63 UCSD patients and 12 of 36 MC-RC2 patients contribute exactly zero to $H$. Each cohort contrast averages all three folds with patient weights. A small gain can reflect limited exposure to a trained network.

\begin{table}[!ht]
\caption{Gains over native zeros ($H$), geometry ($G$), volume ($U$) and training prevalence ($P$), in thousandths of Brier loss. Wins count seeds favoring MRI in that order, out of 20. Annual denotes annualized change. All thresholds are strict. Appendix~\ref{sec:intervals} gives intervals for $G$, $U$ and $P$.}
\label{tab:focus}
\centering\capspace
\fontsize{8.1}{9.5}\selectfont\renewcommand{\arraystretch}{1.18}\setlength{\tabcolsep}{2pt}
\begin{tabular*}{\linewidth}{@{\extracolsep{\fill}}lllrrrrr@{}}
\hline
Cohort & Outcome & Rule & $H$ [95\% interval] & $G$ & $U$ & $P$ & Wins\\\hline
UCSD & Interval 20 & Shared & $0.002\ [-2.696,2.554]$ & $-0.541$ & $-1.726$ & $-11.212$ & 9/4/1/0\\
 &  & Positive & $0.002\ [-2.694,2.546]$ & $-0.583$ & $-1.767$ & $-11.254$ & 10/2/0/0\\
 &  & 256 & $1.962\ [-2.449,6.127]$ & $1.372$ & $0.188$ & $-9.299$ & 17/15/9/0\\
UCSD & Annual 20 & Shared & $0.149\ [-2.128,2.301]$ & $0.019$ & $2.210$ & $-4.038$ & 12/11/19/0\\
 &  & Positive & $0.139\ [-2.126,2.289]$ & $0.004$ & $2.194$ & $-4.054$ & 12/12/19/0\\
 &  & 256 & $1.319\ [-2.077,4.868]$ & $1.040$ & $3.230$ & $-3.018$ & 13/11/20/3\\
MC-RC2 & Interval 20 & Shared & $-0.933\ [-4.866,2.803]$ & $-0.944$ & $-7.050$ & $5.497$ & 9/10/0/20\\
 &  & Positive & $-0.925\ [-4.862,2.814]$ & $-0.931$ & $-7.037$ & $5.510$ & 9/10/0/20\\
 &  & 256 & $-0.525\ [-5.963,4.948]$ & $-0.548$ & $-6.654$ & $5.893$ & 10/10/0/19\\
MC-RC2 & Annual 20 & Shared & $0.779\ [-2.431,4.266]$ & $0.821$ & $-1.175$ & $-0.690$ & 15/14/3/4\\
 &  & Positive & $0.789\ [-2.421,4.275]$ & $0.837$ & $-1.158$ & $-0.674$ & 15/15/3/4\\
 &  & 256 & $1.075\ [-2.426,4.952]$ & $1.110$ & $-0.885$ & $-0.401$ & 14/13/6/6\\

\hline
\end{tabular*}
\end{table}

\begin{figure}[!ht]
\centering
\includegraphics[width=\linewidth]{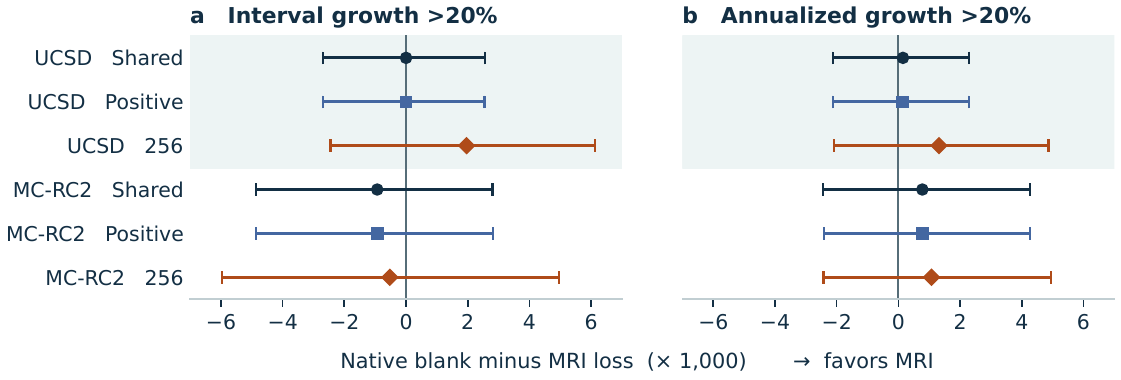}
\caption{Paired MRI gains over the native blank. Both panels use the same scale. Shared and positive-only estimates nearly coincide. The shaded rows show UCSD. Whiskers are conditional 95\% intervals.}
\label{fig:pixel}
\end{figure}

\term{Selection.} Removing zero made all inactive folds select 16 steps. Each change in $H$ at 20\% was at most 0.011 in magnitude. Two-arm and four-arm selection agreed across all six folds. Both often moved together when we reweighted patients and seeds (Appendix~\ref{sec:perturbweights}).

\term{Full budget.} The UCSD interval estimate rose to $+1.962$ with 17 of 20 seeds favoring real pixels. Against volume it fell to $+0.188$ [$-4.842$, 4.978], with 9 wins on the same patients. In MC-RC2 the interval estimate against blanks remained negative ($-0.525$).

\term{A counterexample at 10\%.} At 256 updates for interval growth above 10\%, MRI beat both volume and prevalence on mean loss. The respective gains were $+0.86$ and $+0.56$ in UCSD and $+1.07$ and $+17.50$ in MC-RC2. All four intervals included zero (Table~\ref{tab:contrasts}). So did all 24 intervals for $H$ across cohorts, definitions and rules (Tables~\ref{tab:focus} and~\ref{tab:explore}).
\clearpage\section{What can an image-free correction achieve?}
\subsection{Compare optimization, in-plane support and the full crop}
Let $S_c,F,Z$ be gains over geometry for the scalar, fixed blank and native blank. The four methods differ in the information available to the correction. In particular the scalar and fixed CNN must apply a common logit shift within each fitted model. They parameterize and optimize this shift differently. The following identity adds their successive differences without dividing by a near-zero gain,
\begin{equation}
 \underbrace{G}_{\text{MRI over geometry}}
 =\underbrace{S_c}_{\text{scalar}}
  +\underbrace{(F-S_c)}_{\text{fixed CNN vs.\ scalar}}
  +\underbrace{(Z-F)}_{\text{native vs.\ fixed}}
  +\underbrace{H}_{\text{real vs.\ native}} .
\end{equation}
These are paired comparisons with different optimization dynamics. With either blank, the first convolution receives zeros at every step. Its filter weights have zero data gradient, though AdamW can shrink them. Later offsets can learn. Although both arms add the same geometry logit, neither receives an explicit slice count. $H$ can include through-plane cues as well as tissue contrast.

\begin{table}[!ht]
\caption{Gains and adjacent differences at 20\%, in thousandths of Brier loss. A positive difference favors the arm to the left of its minus sign. Values are rounded independently. Appendix~\ref{sec:alt} gives uncertainty for the two blank-network contrasts.}
\label{tab:controls}
\centering\capspace
\fontsize{8.7}{9.7}\selectfont\renewcommand{\arraystretch}{1.22}\setlength{\tabcolsep}{2pt}
\begin{tabular*}{\linewidth}{@{\extracolsep{\fill}}lllrrrrrr@{}}
\hline
Cohort & Outcome & Rule & $S_c$ & $F$ & $Z$ & $F-S_c$ & $Z-F$ & $H$\\\hline
UCSD & Interval 20 & Shared & $0.001$ & $0.007$ & $-0.543$ & $0.006$ & $-0.550$ & $0.002$\\
 &  & Positive & $-0.008$ & $-0.038$ & $-0.585$ & $-0.030$ & $-0.548$ & $0.002$\\
 &  & 256 & $-0.036$ & $-0.097$ & $-0.590$ & $-0.061$ & $-0.494$ & $1.962$\\
UCSD & Annual 20 & Shared & $-0.003$ & $-0.021$ & $-0.130$ & $-0.018$ & $-0.109$ & $0.149$\\
 &  & Positive & $-0.004$ & $-0.021$ & $-0.135$ & $-0.017$ & $-0.114$ & $0.139$\\
 &  & 256 & $-0.003$ & $-0.021$ & $-0.279$ & $-0.017$ & $-0.258$ & $1.319$\\
MC-RC2 & Interval 20 & Shared & $-0.009$ & $-0.020$ & $-0.012$ & $-0.010$ & $0.008$ & $-0.933$\\
 &  & Positive & $-0.005$ & $-0.019$ & $-0.007$ & $-0.014$ & $0.012$ & $-0.925$\\
 &  & 256 & $0.011$ & $-0.025$ & $-0.024$ & $-0.036$ & $0.001$ & $-0.525$\\
MC-RC2 & Annual 20 & Shared & $0.016$ & $0.002$ & $0.042$ & $-0.014$ & $0.040$ & $0.779$\\
 &  & Positive & $0.018$ & $0.008$ & $0.048$ & $-0.011$ & $0.041$ & $0.789$\\
 &  & 256 & $0.019$ & $-0.001$ & $0.035$ & $-0.020$ & $0.036$ & $1.075$\\

\hline
\end{tabular*}
\end{table}

\subsection{Little evidence for a reproducible blank-network gain}
\term{UCSD.} For interval growth at the exploratory 256 updates, observed gains were $-0.036$ for the scalar over geometry, $-0.061$ for the fixed blank over the scalar, $-0.494$ for the native over the fixed blank and $+1.962$ for MRI over the native blank. Paired intervals for all three adjacent corrections included zero. The net gain over geometry was 1.372, compared with 0.188 over volume and $-9.299$ over prevalence.

\term{MC-RC2.} For interval growth at 256 updates, the four terms were $+0.011$, $-0.036$, $+0.001$ and $-0.525$. The native and fixed blanks had almost identical mean loss, with a paired difference of $+0.001$ [$-0.307$, 0.362]. Across both cohorts all 20\% intervals for $F-S_c$ and $Z-F$ included zero. This leaves room for either benefit or harm from changing the parameterization or spatial support.

\term{Calibration.} A cross-fitted intercept can move predictions even though a constant shift is redundant at the geometry training optimum. The inner models fit fewer patients than the outer model. Their mean calibration errors may transfer poorly. For MC-RC2 interval growth at 20\%, the intercept scored 207.149, geometry 204.971 and volume alone 198.865. Shared MRI scored 205.915. Its gain of 1.234 over the intercept disappears against either unadjusted model. Appendix~\ref{sec:abs} reports absolute losses.
\clearpage\section{Where did the change under longer training arise?}
\subsection{A decomposition on the probability scale}
For any interval, let $\bar p_k$ be the mean probability over seeds. The mean squared error across seeds equals the squared error of $\bar p_k$ plus the variance of $p_k$ with divisor 20 \cite{krogh}. Write $\langle\cdot\rangle$ for interval averaging within patient followed by equal patient averaging. Then $H=E+V$, with
\begin{align}
 E&=1{,}000\langle(\bar p_{\rm native}-Y)^2-(\bar p_{\rm MRI}-Y)^2\rangle,\\
 V&=1{,}000\langle\operatorname{Var}_s(p_{\rm native})-\operatorname{Var}_s(p_{\rm MRI})\rangle .
\end{align}
$E$ compares two ensembles. Negative $V$ means greater variability across MRI fits. For each resample we first rebuild the ensemble probabilities with the sampled seeds. This preserves the dependence between $E$ and $V$ when comparing rules.

\begin{table}[!ht]
\caption{Change in the pixel contrast and its components. Pos. excludes only zero. Intervals are formed on paired changes, in thousandths. Appendix~\ref{sec:intervals} reports uncertainty for each component.}
\label{tab:delta}
\centering\capspace
\fontsize{8.45}{9.4}\selectfont\renewcommand{\arraystretch}{1.19}\setlength{\tabcolsep}{2pt}
\begin{tabular*}{\linewidth}{@{\extracolsep{\fill}}lllrrr@{}}
\hline
Cohort & Outcome & Difference & $\Delta H$ [95\% interval] & $\Delta E$ & $\Delta V$\\\hline
UCSD & Interval 20 & Pos. $-$ shared & $0.000\ [-0.054,0.054]$ & $0.001$ & $-0.001$\\
 &  & 256 $-$ shared & $1.960\ [-1.473,5.347]$ & $2.461$ & $-0.501$\\
 &  & 256 $-$ pos. & $1.960\ [-1.480,5.350]$ & $2.460$ & $-0.500$\\
UCSD & Annual 20 & Pos. $-$ shared & $-0.011\ [-0.058,0.031]$ & $-0.010$ & $-0.001$\\
 &  & 256 $-$ shared & $1.169\ [-1.451,3.964]$ & $1.551$ & $-0.382$\\
 &  & 256 $-$ pos. & $1.180\ [-1.432,3.963]$ & $1.561$ & $-0.381$\\
MC-RC2 & Interval 20 & Pos. $-$ shared & $0.008\ [-0.013,0.040]$ & $0.008$ & $0.000$\\
 &  & 256 $-$ shared & $0.408\ [-3.622,4.612]$ & $0.995$ & $-0.587$\\
 &  & 256 $-$ pos. & $0.400\ [-3.638,4.614]$ & $0.987$ & $-0.587$\\
MC-RC2 & Annual 20 & Pos. $-$ shared & $0.010\ [-0.029,0.055]$ & $0.011$ & $-0.001$\\
 &  & 256 $-$ shared & $0.297\ [-1.182,2.140]$ & $0.482$ & $-0.185$\\
 &  & 256 $-$ pos. & $0.286\ [-1.206,2.147]$ & $0.471$ & $-0.185$\\

\hline
\end{tabular*}
\end{table}

\subsection{Where the UCSD comparison gets its weight}
For UCSD interval growth, moving from shared selection to 256 steps improved the ensemble contrast by 2.461 [$-0.907$, 5.877]. Greater relative seed variation offset 0.501 of this difference ($\Delta V$ [$-0.746$, $-0.250$]). The combined change was $+1.960$ [$-1.473$, 5.347]. The annualized estimate showed the same pattern. The ensemble component remains imprecise. This arithmetic alone cannot identify a biological signal.

Fold 1 already used 256 steps. Folds 0 and 2 moved from 0 to 256. Their interval $H$ values at 256 were 4.399 and 1.482. With one third of the patients in each fold, $(4.399+1.482)/3$ accounts for the entire change up to rounding. The corresponding annualized calculation is $(2.781+0.726)/3$. No positive-step penalty changed in this comparison.

In fold 0 the UCSD interval gain at 256 steps was 4.399 [$-5.475$, 13.663]. The corresponding within-fold gain in fold 2 was 1.482 [$-1.247$, 5.245], contributing 0.494 after weighting. Even the largest point estimate has wide uncertainty. In the already active fold 1 an ensemble gain of 0.999 and a variance term of $-0.993$ almost canceled under every rule. Appendix~\ref{sec:fv} gives the fold decomposition.

In MC-RC2 only fold 1 changed. For interval growth the ensemble contrast rose by 0.995 and the variance contrast fell by 0.587, leaving a change of 0.408. Both 20\% outcomes showed this partial cancellation. All paired intervals for $\Delta H$ included zero. Neither cohort identifies an optimal budget.
\clearpage\section{Changing the outcome can change the attribution}
\label{sec:cross}
\subsection{Two ways to compare the same fitted models}
Let $H(a,b)$ compare the native blank and MRI fitted to target $a$ but scored on label $b$. We crossed all four training targets with all four labels. A fit change replaces both predictors, including the outcome-specific geometry coefficients. Within a split the four outcomes share a geometry penalty, and the four arms and outcomes share a training choice. We reuse the original fits without retuning on the test folds. An off-diagonal score evaluates forecasts that still target their original outcome.
\begin{equation}
\label{eq:route}
H(b,b)-H(a,a)=
\underbrace{H(a,b)-H(a,a)}_{\text{change scoring labels}}+
\underbrace{H(b,b)-H(a,b)}_{\text{replace both fits}}.
\end{equation}
We can also pass through $H(b,a)$, first changing the fits and then the labels. We compute each difference in the same paired draw. The same two paths apply to the comparison against geometry.

\begin{figure}[!ht]
\centering
\includegraphics[width=.99\linewidth]{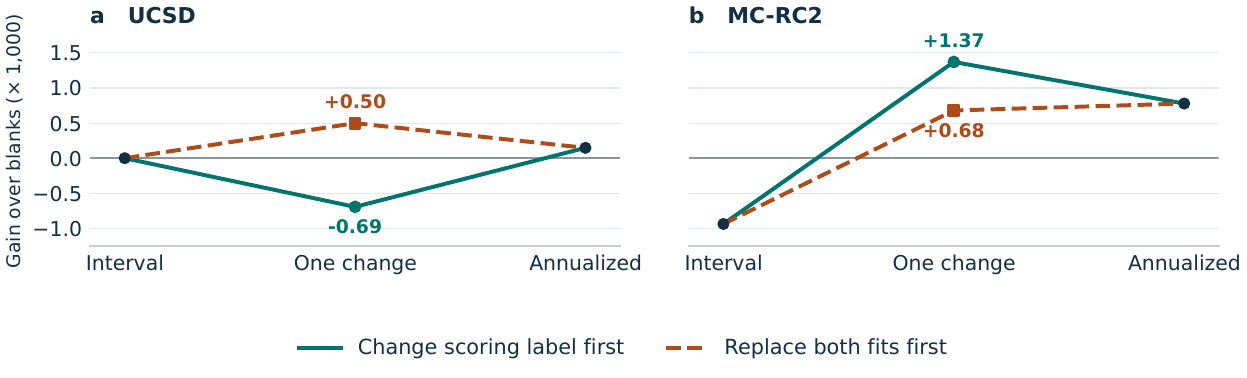}
\caption{MRI gain over native blanks at 20\% under shared selection. Both paths connect the same interval and annualized results. Middle labels give gains rounded directly from crossed scores. The solid line changes labels first and the dashed line replaces both fits first. Appendix~\ref{sec:extra} reports conditional intervals.}
\label{fig:cross}
\end{figure}

\begin{table}[!ht]
\caption{Changes in $H$ in thousandths on switching to annualized growth. Counts give all label changes / those in folds with updates. Paths reverse the order of rescoring and refitting. In UCSD at 10\% (7 / 1), either rescoring step could reveal one patient's forecast gap. We report only the total in Table~\ref{tab:endpoint}.}
\label{tab:switch}
\centering\capspace
\fontsize{8.8}{10}\selectfont\renewcommand{\arraystretch}{1.15}\setlength{\tabcolsep}{2pt}
\begin{tabular*}{\linewidth}{@{\extracolsep{\fill}}lrrrrrrr@{}}
\hline
Cohort & Cutoff (\%) & Counts & Label & Then fit & Fit & Then label & Total\\\hline
UCSD & 20 & 13 / 4 & $-0.695$ & $0.842$ & $0.495$ & $-0.347$ & $0.147$\\
MC-RC2 & 20 & 7 / 5 & $2.305$ & $-0.593$ & $1.618$ & $0.094$ & $1.711$\\
MC-RC2 & 10 & 9 / 5 & $3.077$ & $-3.039$ & $-1.390$ & $1.428$ & $0.038$\\

\hline
\end{tabular*}
\end{table}

\term{Does the fitted-model contrast depend on the label?} In MC-RC2 at 20\%, replacing both fits contributed $-0.593$ on annualized labels and $+1.618$ on interval labels. Their paired difference $D$ was $-2.211$ [$-6.020$, 0.177]. In UCSD it was $+0.348$ [$-0.217$, 1.358]. Only five changed labels in MC-RC2 and four in UCSD were in folds with updates. The MC-RC2 sign reversal describes these point estimates. Both intervals for $D$ allow either direction. The total change in $H$ was $+1.711$ [$-1.766$, 5.601] in MC-RC2 and $+0.147$ [$-2.511$, 2.603] in UCSD.

\term{Both models can improve.} In MC-RC2 at 10\%, scoring on annualized labels and replacing interval fits reduced blank loss from 219.807 to 204.442 and MRI loss from 214.040 to 201.714. The blank improved more, so $H$ fell by 3.039. This nearly offset the $+3.077$ from rescoring. The small net estimate of $+0.038$ is specific to this training choice (Appendix~\ref{sec:extra}).
\clearpage\section{How sensitive is the gain to measured follow-up volume?}
\label{sec:stress}
\subsection{A shift in follow-up volume moves the scoring boundary}
We multiply $V_1$ by $1+\delta$, with $\delta=\pm0.05$, only in its follow-up role. The same scan can start the next pair, where we leave it unchanged. We freeze timing, eligibility, training and forecasts. Let $\tau=c$ for interval growth or $ct$ for annualized growth. Writing $q=V_1/V_0-1$, the new label is positive when
\[
(1+\delta)(1+q)-1>\tau\quad\Longleftrightarrow\quad
q>\frac{\tau-\delta}{1+\delta}.
\]
For interval growth above 20\%, a $-5\%$ shift raises the threshold to 26.32\% and a $+5\%$ shift lowers it to 14.29\%. For a scan less than a quarter year after baseline, even unchanged volume would meet the annualized 20\% rule after a $+5\%$ shift. A common proportional shift at both visits would cancel in the ratio.

The shifts are illustrative. Observer agreement varies with tumor size \cite{cornelissen}. The shifts probe a differential bias, with no assumed error distribution. Section~\ref{sec:reader} uses observed contour differences in a subset. The shifts omit correlated errors across visits and error in $V_0$, which enters both the model and the label denominator. A changed starting mask could also change the crop.

\term{Which flips matter?} Let $p_M$ and $p_Z$ be the MRI and native-blank forecasts. Expanding their squared losses under fixed predictions gives
\begin{equation}
\label{eq:influence}
H_\delta-H_0=2{,}000\,\mathbb{E}_w[(Y_\delta-Y_0)(p_M-p_Z)].
\end{equation}
Here $\mathbb{E}_w$ averages seeds and intervals within patient, then patients equally. A changed label contributes zero when the models agree. For Eq.~\eqref{eq:route}, replacing $Y_\delta-Y_0$ with $Y_b-Y_a$ gives the rescoring step. Its dependence on order comes entirely from changes in the forecast gap $p_M-p_Z$ on those same discordant intervals.

\begin{table}[!ht]
\caption{Shared selection. Each direction lists all changed labels / those in folds with updates. The final column counts all distinct affected patients in each direction. Table~\ref{tab:stressci} gives selected scores.}
\label{tab:shift}
\centering\capspace
\fontsize{9}{10}\selectfont\renewcommand{\arraystretch}{1.14}\setlength{\tabcolsep}{2pt}
\begin{tabular*}{\linewidth}{@{\extracolsep{\fill}}llrrr@{}}
\hline
Cohort & Outcome & $-5\%$ & $+5\%$ & Patients $-/+$\\\hline
UCSD & Interval 20 & 7 / 5 & 2 / 1 & 7 / 2\\
UCSD & Annual 20 & 9 / 3 & 6 / 4 & 9 / 6\\
UCSD & Interval 10 & 13 / 4 & 11 / 3 & 12 / 10\\
UCSD & Annual 10 & 10 / 3 & 9 / 2 & 10 / 8\\
MC-RC2 & Interval 20 & 4 / 3 & 4 / 2 & 4 / 4\\
MC-RC2 & Annual 20 & 4 / 3 & 1 / 0 & 4 / 1\\
MC-RC2 & Interval 10 & 5 / 1 & 2 / 1 & 4 / 2\\
MC-RC2 & Annual 10 & 1 / 0 & 4 / 3 & 1 / 4\\

\hline
\end{tabular*}
\end{table}

\term{Equal counts, unequal shifts.} In MC-RC2, four interval labels at 20\% changed each way, in different pairs. Lowering volume moved $H$ from $-0.933$ to $+0.702$. Raising it moved $H$ to $-2.798$. These signs are uncertain. All 48 conditional intervals for the shifted gains included zero across two cohorts, four outcomes, three rules and two directions.

\term{Sparse changes.} All 16 shared-rule intervals for the \emph{change} in gain also included zero. In 13 scenarios at most three flips could contribute. Resampling can omit every affected patient, placing mass exactly at zero (Appendix~\ref{sec:extra}). This limits what these intervals can establish about robustness.
\clearpage\section{Exploratory analysis of second contours in UCSD}
\label{sec:reader}
\subsection{Two sets of contours on the same scans}
UCSD V2 provides second expert contours for 118 examinations in 38 patients \cite{ucsd}. Both visits were covered for 26 of 115 intervals (38 scans in 12 patients). Median starting volume was 631.4\,mm$^3$ here and 95.8\,mm$^3$ in the remaining intervals. We kept the original folds, forecasts, geometry and crops. We changed both volumes only for scoring. A third label indicated an increase in the interval report, with expert adjudication when needed. We could not verify independence or blinding for either alternative.

Median Dice overlap was 0.945. The median absolute volume difference relative to the original was 5.28\%. Growth estimates differed by a median of 7.01 percentage points in absolute value. At 20\%, six labels changed in five patients. Each set of threshold labels disagreed with the report on eight intervals. All three agreed on 15 of 26.

\begin{figure}[!ht]
\centering
\includegraphics[width=\linewidth]{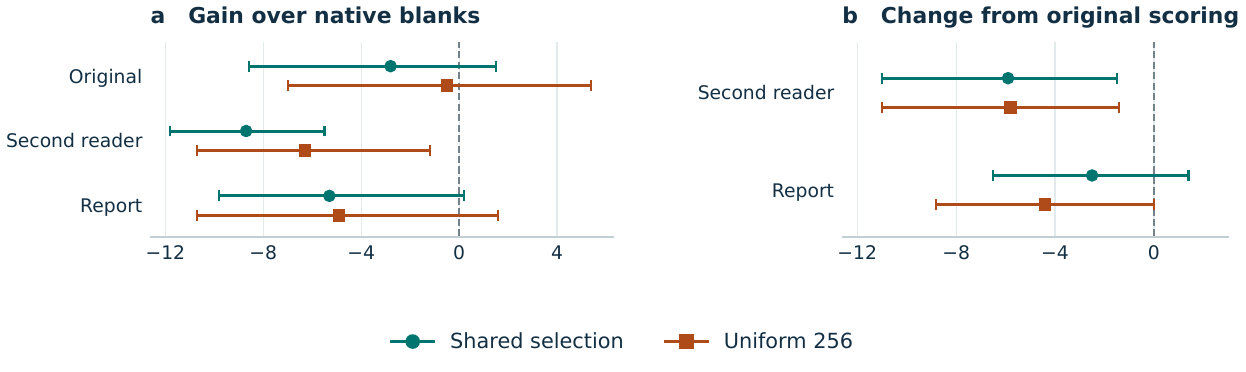}
\caption{Frozen UCSD forecasts trained for interval growth above 20\%. Left, $H$ in thousandths of Brier loss for three labels on the same 26 intervals. Right, change from original scoring. Reported increase has no specified 20\% threshold. It can change the outcome definition as well as the measurement. Positive $H$ favors MRI. Bars show conditional 95\% intervals from 50,000 paired draws, except the report change at 256 updates (two million, Appendix~\ref{sec:readerapp}).}
\label{fig:reader}
\end{figure}

\subsection{Different disagreements, the same shift under shared selection}
Three of six label changes lay outside both follow-up perturbations. All three fell in zero-update folds and contributed nothing to the shared contrast. The other three involved three patients in one fold. Lowering follow-up volume by 5\% flipped four labels and reproduced those three contributions exactly under shared tuning (Table~\ref{tab:reader-gain}).

MRI loss fell from 0.324 to 0.315 and blank loss from 0.322 to 0.307. The blank improved more, so $H$ fell by 5.9 thousandths. The conditional 95\% interval for this change was $[-11.0,-1.5]$ with fixed fold sizes and $[-13.7,0.0]$ when pooling patients for resampling. At 256 steps the change was $-5.8$. Omitting the driving fold left zero under shared tuning and less than 0.2 in magnitude at 256 steps. Requiring positive updates also gave a negative change. These comparisons share patients and some fits.

\term{Spacing.} The contours disagreed on four of 12 intervals with a native voxel spacing ratio above 1.2 on any axis and two of 14 otherwise. Both groups included field strength changes (Appendix~\ref{sec:readerapp}).
\clearpage\section{Discussion}
\begingroup\fontsize{9.65}{11.35}\selectfont
\subsection{What is the comparator?}
At 256 updates the UCSD gain for interval growth above 20\% fell from 1.962 over native blanks to 1.372 over geometry and 0.188 over volume. It was negative against training prevalence. The geometry comparison includes fitting a correction as well as restoring the crop.

\begin{figure}[!ht]
\centering
\includegraphics[width=\linewidth]{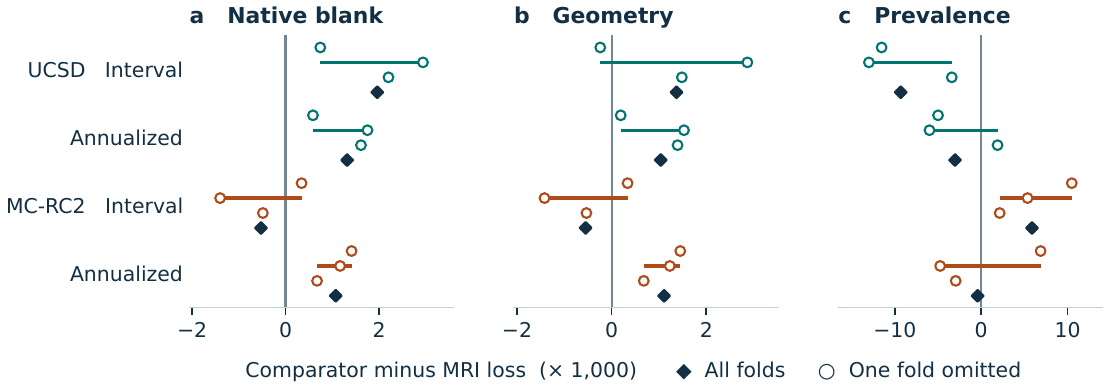}
\caption{Fold influence at 256 updates for the 20\% outcomes. Circles omit folds 0, 1 and 2 from top to bottom with forecasts fixed. Lines span the estimates. Diamonds use all patients. Scales differ.}
\label{fig:omit}
\end{figure}

Omitting UCSD fold 0 reduced the interval gain over blanks to 0.744 and reversed the geometry comparison ($-0.239$). Prevalence beat MRI under every omission. Omitting MC-RC2 fold 0 moved the interval gain over blanks from $-0.525$ to $+0.344$. Training sets overlap.

\term{Why volume won across seeds.} For MC-RC2 interval growth above 20\%, volume beat shared MRI by 7.050 [1.261, 13.346] and won all 20 runs. Fold 1 selected zero updates. Its fixed gap contributed $18.545\times12/36=6.182$ where MRI and blank forecasts were identical. Omitting it left 1.303.

\subsection{How do contours, eligibility and visit choice affect the comparison?}
In 12 UCSD patients, second contours and a 5\% reduction in follow-up volume each reduced shared $H$ by 5.9 thousandths. Only three flips in one fold contributed. The centered term was small (Tables~\ref{tab:reader-gain} and~\ref{tab:location}). This subset favored larger tumors. Same-scan contours cannot estimate repeat acquisition error.

\term{Which patients?} Restricting UCSD scoring to records without treatment lowered both shared $H$ estimates at 20\%. For interval growth the upper bound of this change crossed zero across sampling schemes (Table~\ref{tab:population}). Ordering risks at 10\% and 20\% changed each shared $H$ at 20\% by less than 0.1 thousandths. Follow-up may depend on prior findings \cite{sisk,marinelli}.

\term{Which visit?} From first to last pairs, 256-step interval gains over blanks at 20\% went from negative to positive in both cohorts. MC-RC2 positives fell from 14/36 to 7/36. With labels fixed, gains from replacing forecasts were uncertain (Tables~\ref{tab:visits} and~\ref{tab:visitparts}). Last visits are known retrospectively.

\term{Which steps were independent?} We held patients out of forecast fitting. UCSD experts corrected proposals from a 3D nnU-Net trained on the separate Vestibular-Schwannoma-SEG dataset \cite{ucsd}. MC-RC2 began with external training, then used cohort scans to refine its segmenter with expert review \cite{mcworkflow}. We cannot map that training to our patient folds (Appendix~\ref{sec:maskcheck}). Contours determine eligibility, geometry, crop boundaries and labels. An error can change both the MRI content and the scored outcome. Sharing masks need not cancel this effect. Its direction is unknown.

Earlier evaluations included all reserves. Intervals omit refitting, reselection and prior exploration. We used one architecture and budget, omitted prior growth and set no equivalence margin.

\term{Conclusion.} With shared tuning, restoring the crop showed no consistent advantage given these masks. A prospective test should use new patients, fix the horizon, match all three crop dimensions and vary input and scoring contours separately.
\endgroup

\clearpage\appendix
\section{Absolute Brier losses}
\label{sec:abs}
Tables report Brier losses in thousandths. Divide by 1,000 to recover the unscaled score. Smaller values indicate more accurate probabilities. Each prediction uses a model fitted without that patient's records. Test patients receive equal weight across all folds, so a smaller fold contributes proportionally less.

\begin{table}[!ht]
\caption{Training prevalence, volume alone, geometry and geometry with the cross-fitted intercept. These baselines are identical under all three training rules. The outcome suffix gives the percent cutoff.}
\label{tab:baseline}
\centering\capspace
\fontsize{9.1}{10.1}\selectfont\renewcommand{\arraystretch}{1.16}\setlength{\tabcolsep}{2pt}
\begin{tabular*}{\linewidth}{@{\extracolsep{\fill}}llrrrr@{}}
\hline
Cohort & Outcome & Prevalence & Volume & Geometry & Intercept\\\hline
UCSD & Interval 20 & 229.434 & 238.921 & 240.105 & 242.353\\
UCSD & Annual 20 & 236.888 & 243.136 & 240.946 & 241.762\\
UCSD & Interval 10 & 248.961 & 249.265 & 250.148 & 250.855\\
UCSD & Annual 10 & 249.675 & 252.872 & 251.469 & 251.970\\
MC-RC2 & Interval 20 & 211.412 & 198.865 & 204.971 & 207.149\\
MC-RC2 & Annual 20 & 176.306 & 175.822 & 177.817 & 180.418\\
MC-RC2 & Interval 10 & 242.820 & 226.393 & 231.012 & 231.342\\
MC-RC2 & Annual 10 & 200.637 & 201.745 & 204.553 & 203.488\\

\hline
\end{tabular*}
\end{table}

\begin{table}[!ht]
\caption{Mean single-run loss for each correction. All columns include the frozen geometry logit. Fixed and native describe the two zero inputs. Positive omits zero updates from selection.}
\label{tab:absolute}
\centering\capspace
\fontsize{8.9}{9.9}\selectfont\renewcommand{\arraystretch}{1.13}\setlength{\tabcolsep}{2pt}
\begin{tabular*}{\linewidth}{@{\extracolsep{\fill}}lllrrrr@{}}
\hline
Cohort & Outcome & Rule & Scalar & Fixed & Native & MRI\\\hline
UCSD & Interval 20 & Shared & 240.105 & 240.098 & 240.649 & 240.647\\
 &  & Positive & 240.113 & 240.143 & 240.691 & 240.688\\
 &  & 256 & 240.141 & 240.202 & 240.696 & 238.733\\
UCSD & Annual 20 & Shared & 240.949 & 240.966 & 241.076 & 240.926\\
 &  & Positive & 240.950 & 240.966 & 241.080 & 240.942\\
 &  & 256 & 240.949 & 240.966 & 241.225 & 239.906\\
UCSD & Interval 10 & Shared & 250.149 & 250.151 & 250.403 & 250.645\\
 &  & Positive & 250.152 & 250.173 & 250.424 & 250.675\\
 &  & 256 & 250.176 & 250.224 & 250.215 & 248.404\\
UCSD & Annual 10 & Shared & 251.469 & 251.470 & 251.917 & 253.060\\
 &  & Positive & 251.473 & 251.484 & 251.933 & 253.085\\
 &  & 256 & 251.487 & 251.530 & 251.938 & 251.699\\
MC-RC2 & Interval 20 & Shared & 204.980 & 204.991 & 204.983 & 205.915\\
 &  & Positive & 204.976 & 204.990 & 204.978 & 205.902\\
 &  & 256 & 204.960 & 204.996 & 204.995 & 205.519\\
MC-RC2 & Annual 20 & Shared & 177.801 & 177.815 & 177.775 & 176.997\\
 &  & Positive & 177.799 & 177.810 & 177.769 & 176.980\\
 &  & 256 & 177.798 & 177.818 & 177.782 & 176.707\\
MC-RC2 & Interval 10 & Shared & 231.014 & 231.031 & 231.198 & 228.508\\
 &  & Positive & 231.014 & 231.032 & 231.198 & 228.508\\
 &  & 256 & 231.016 & 231.036 & 231.184 & 225.319\\
MC-RC2 & Annual 10 & Shared & 204.531 & 204.544 & 204.442 & 201.714\\
 &  & Positive & 204.533 & 204.552 & 204.450 & 201.729\\
 &  & 256 & 204.536 & 204.543 & 204.459 & 201.395\\

\hline
\end{tabular*}
\end{table}

In UCSD, prevalence had lower loss than geometry on all four outcomes. In MC-RC2, geometry beat prevalence for interval growth at 20\% but lost for annualized growth at 20\%. Volume had the lowest loss of the four baselines for both.
\clearpage\section{Adjacent contrasts and exploratory outcomes}
\label{sec:alt}
Table~\ref{tab:direct} compares two ways to learn a constant, then varies spatial support.

\begin{table}[!ht]
\caption{Paired 95\% intervals at the 20\% threshold. Positive values favor the fixed CNN over a scalar in the first column and native blanks over fixed blanks in the second.}
\label{tab:direct}
\centering\capspace
\fontsize{8.7}{9.7}\selectfont\renewcommand{\arraystretch}{1.10}\setlength{\tabcolsep}{2pt}
\begin{tabular*}{\linewidth}{@{\extracolsep{\fill}}lllrr@{}}
\hline
Cohort & Outcome & Rule & Fixed over scalar & Native over fixed\\\hline
UCSD & Interval 20 & Shared & $0.006\ [-0.148,0.158]$ & $-0.550\ [-1.817,0.499]$\\
 &  & Positive & $-0.030\ [-0.191,0.131]$ & $-0.548\ [-1.816,0.502]$\\
 &  & 256 & $-0.061\ [-0.282,0.147]$ & $-0.494\ [-1.791,0.570]$\\
UCSD & Annual 20 & Shared & $-0.018\ [-0.141,0.065]$ & $-0.109\ [-0.499,0.262]$\\
 &  & Positive & $-0.017\ [-0.168,0.105]$ & $-0.114\ [-0.502,0.255]$\\
 &  & 256 & $-0.017\ [-0.188,0.141]$ & $-0.258\ [-0.736,0.191]$\\
MC-RC2 & Interval 20 & Shared & $-0.010\ [-0.132,0.104]$ & $0.008\ [-0.291,0.372]$\\
 &  & Positive & $-0.014\ [-0.137,0.099]$ & $0.012\ [-0.285,0.374]$\\
 &  & 256 & $-0.036\ [-0.182,0.090]$ & $0.001\ [-0.307,0.362]$\\
MC-RC2 & Annual 20 & Shared & $-0.014\ [-0.098,0.054]$ & $0.040\ [-0.062,0.157]$\\
 &  & Positive & $-0.011\ [-0.101,0.066]$ & $0.041\ [-0.061,0.158]$\\
 &  & 256 & $-0.020\ [-0.113,0.067]$ & $0.036\ [-0.074,0.161]$\\

\hline
\end{tabular*}
\end{table}

All 24 intervals span zero. The data do not establish a stable benefit from additional parameters or native shape. They cannot establish equivalent forecasts either.

\begin{table}[!ht]
\caption{Full-sample 10\% results (top) and frozen annualized scores at $\geq183$ days (bottom). $H$ compares MRI with native blanks. $S_c,F,Z,G$ compare each correction with geometry.}
\label{tab:explore}
\centering\capspace
\fontsize{8.5}{9.5}\selectfont\renewcommand{\arraystretch}{1.08}\setlength{\tabcolsep}{2pt}
\begin{tabular*}{\linewidth}{@{\extracolsep{\fill}}lllrrrrr@{}}
\hline
Cohort & Outcome & Rule & $H$ [95\% interval] & $S_c$ & $F$ & $Z$ & $G$\\\hline
UCSD & Interval 10 & Shared & $-0.242\ [-3.075,2.396]$ & $0.000$ & $-0.002$ & $-0.255$ & $-0.497$\\
 &  & Positive & $-0.251\ [-3.078,2.385]$ & $-0.004$ & $-0.024$ & $-0.276$ & $-0.527$\\
 &  & 256 & $1.811\ [-2.074,5.709]$ & $-0.027$ & $-0.076$ & $-0.067$ & $1.744$\\
UCSD & Annual 10 & Shared & $-1.142\ [-4.568,1.969]$ & $0.000$ & $-0.001$ & $-0.448$ & $-1.591$\\
 &  & Positive & $-1.152\ [-4.575,1.961]$ & $-0.004$ & $-0.015$ & $-0.464$ & $-1.616$\\
 &  & 256 & $0.240\ [-4.325,4.502]$ & $-0.017$ & $-0.061$ & $-0.469$ & $-0.230$\\
MC-RC2 & Interval 10 & Shared & $2.690\ [-3.770,8.879]$ & $-0.002$ & $-0.019$ & $-0.186$ & $2.503$\\
 &  & Positive & $2.690\ [-3.776,8.876]$ & $-0.003$ & $-0.021$ & $-0.186$ & $2.504$\\
 &  & 256 & $5.865\ [-1.132,13.133]$ & $-0.004$ & $-0.024$ & $-0.173$ & $5.692$\\
MC-RC2 & Annual 10 & Shared & $2.728\ [-3.527,9.913]$ & $0.022$ & $0.008$ & $0.111$ & $2.838$\\
 &  & Positive & $2.721\ [-3.529,9.930]$ & $0.020$ & $0.001$ & $0.103$ & $2.824$\\
 &  & 256 & $3.064\ [-3.479,10.484]$ & $0.017$ & $0.010$ & $0.094$ & $3.158$\\

\hline
\end{tabular*}\par\vspace{5pt}
\fontsize{8.1}{9.5}\selectfont
\begin{tabular*}{\linewidth}{@{\extracolsep{\fill}}lrrrrr@{}}
\hline
Cohort & Pairs/people & \%/yr & Shared $H$ [95\%] & Positive $H$ [95\%] & 256 $H$ [95\%]\\\hline
UCSD & 93/54 & 20 & $1.491\ [-0.380,3.530]$ & $1.484\ [-0.391,3.510]$ & $2.081\ [-1.332,5.830]$\\
UCSD & 93/54 & 10 & $0.601\ [-2.894,3.870]$ & $0.585\ [-2.912,3.853]$ & $1.102\ [-4.026,5.998]$\\
MC-RC2 & 79/36 & 20 & -- & -- & --\\
MC-RC2 & 79/36 & 10 & -- & -- & --\\

\hline
\end{tabular*}
\end{table}

For MC-RC2 annualized 10\%, shared MRI beat blanks in 19 of 20 seeds, yet its mean gain over volume was only 0.030. For interval 10\%, omitting fold 2 reduced shared $H$ to 0.042.

\term{Short follow-up.} Nine of 197 intervals lasted under 90 days and 25 under 183 days. One and two changes, respectively, were near the annualized 20\% boundary ($|q-0.2t|\leq0.01$). None were as close at 10\%. This band does not estimate contour error.

We froze forecasts and reweighted retained patients equally after inspection. All 12 conditional intervals include zero (10,000 paired draws as in Section~4). Dashes withhold MC-RC2 estimates to prevent disclosure by subtraction across rules and populations. Shared UCSD $H$ rose from 0.149 to 1.491 at 20\% and from $-1.142$ to 0.601 at 10\%. Removing nine patients along with short pairs precludes attributing these shifts to measurement error.
\clearpage\section{Intervals for baseline comparisons and decomposition}
\label{sec:intervals}
\begin{table}[!ht]
\caption{MRI gains against geometry, volume alone and training prevalence. All columns use the same held-out predictions and the same paired draws. Values are in thousandths of Brier loss.}
\label{tab:contrasts}
\centering\capspace
\fontsize{7.9}{9.4}\selectfont\renewcommand{\arraystretch}{1.08}\setlength{\tabcolsep}{2pt}
\begin{tabular*}{\linewidth}{@{\extracolsep{\fill}}lllrrr@{}}
\hline
Cohort & Outcome & Rule & $G$ [95\% interval] & $U$ [95\% interval] & $P$ [95\% interval]\\\hline
UCSD & Interval 20 & Shared & $-0.54\ [-3.83,2.46]$ & $-1.73\ [-5.49,1.67]$ & $-11.21\ [-25.29,1.73]$\\
 &  & Positive & $-0.58\ [-3.87,2.40]$ & $-1.77\ [-5.53,1.65]$ & $-11.25\ [-25.34,1.71]$\\
 &  & 256 & $1.37\ [-3.42,5.85]$ & $0.19\ [-4.84,4.98]$ & $-9.30\ [-23.43,3.87]$\\
UCSD & Annual 20 & Shared & $0.02\ [-2.43,2.31]$ & $2.21\ [-4.89,9.48]$ & $-4.04\ [-16.83,8.69]$\\
 &  & Positive & $0.00\ [-2.45,2.31]$ & $2.19\ [-4.99,9.56]$ & $-4.05\ [-16.91,8.73]$\\
 &  & 256 & $1.04\ [-2.56,4.85]$ & $3.23\ [-4.77,11.42]$ & $-3.02\ [-16.38,10.27]$\\
UCSD & Interval 10 & Shared & $-0.50\ [-4.10,2.82]$ & $-1.38\ [-5.54,2.80]$ & $-1.68\ [-18.60,14.71]$\\
 &  & Positive & $-0.53\ [-4.11,2.79]$ & $-1.41\ [-5.60,2.83]$ & $-1.71\ [-18.62,14.70]$\\
 &  & 256 & $1.74\ [-2.81,6.15]$ & $0.86\ [-4.34,6.28]$ & $0.56\ [-16.04,16.69]$\\
UCSD & Annual 10 & Shared & $-1.59\ [-5.74,2.23]$ & $-0.19\ [-7.49,7.57]$ & $-3.39\ [-18.68,11.93]$\\
 &  & Positive & $-1.62\ [-5.77,2.21]$ & $-0.21\ [-7.57,7.59]$ & $-3.41\ [-18.75,11.93]$\\
 &  & 256 & $-0.23\ [-5.50,4.61]$ & $1.17\ [-7.16,9.74]$ & $-2.02\ [-16.75,12.99]$\\
MC-RC2 & Interval 20 & Shared & $-0.94\ [-4.92,2.88]$ & $-7.05\ [-13.35,-1.26]$ & $5.50\ [-21.72,30.86]$\\
 &  & Positive & $-0.93\ [-4.90,2.89]$ & $-7.04\ [-13.34,-1.24]$ & $5.51\ [-21.69,30.86]$\\
 &  & 256 & $-0.55\ [-6.06,4.98]$ & $-6.65\ [-14.01,0.41]$ & $5.89\ [-22.16,32.97]$\\
MC-RC2 & Annual 20 & Shared & $0.82\ [-2.41,4.37]$ & $-1.17\ [-6.68,4.07]$ & $-0.69\ [-19.33,16.32]$\\
 &  & Positive & $0.84\ [-2.40,4.40]$ & $-1.16\ [-6.67,4.09]$ & $-0.67\ [-19.31,16.33]$\\
 &  & 256 & $1.11\ [-2.41,5.03]$ & $-0.88\ [-6.13,4.14]$ & $-0.40\ [-18.95,16.80]$\\
MC-RC2 & Interval 10 & Shared & $2.50\ [-4.41,9.05]$ & $-2.12\ [-11.06,6.26]$ & $14.31\ [-20.14,45.57]$\\
 &  & Positive & $2.50\ [-4.42,9.05]$ & $-2.12\ [-11.06,6.25]$ & $14.31\ [-20.13,45.56]$\\
 &  & 256 & $5.69\ [-1.76,13.21]$ & $1.07\ [-8.46,10.05]$ & $17.50\ [-17.14,49.21]$\\
MC-RC2 & Annual 10 & Shared & $2.84\ [-3.46,10.12]$ & $0.03\ [-8.65,8.95]$ & $-1.08\ [-21.08,17.60]$\\
 &  & Positive & $2.82\ [-3.49,10.10]$ & $0.02\ [-8.73,8.96]$ & $-1.09\ [-21.09,17.58]$\\
 &  & 256 & $3.16\ [-3.49,10.72]$ & $0.35\ [-8.15,9.13]$ & $-0.76\ [-20.88,18.12]$\\

\hline
\end{tabular*}
\end{table}

\begin{table}[!ht]
\caption{Paired changes in ensemble performance and seed variance at 20\%. These are differences between training rules. Zero endpoints can reflect rounding. Table~\ref{tab:delta} gives their total.}
\label{tab:changes}
\centering\capspace
\fontsize{8.3}{9.3}\selectfont\renewcommand{\arraystretch}{1.09}\setlength{\tabcolsep}{2pt}
\begin{tabular*}{\linewidth}{@{\extracolsep{\fill}}lllrr@{}}
\hline
Cohort & Outcome & Difference & $\Delta E$ [95\% interval] & $\Delta V$ [95\% interval]\\\hline
UCSD & Interval 20 & Pos. $-$ shared & $0.001\ [-0.053,0.054]$ & $-0.0006\ [-0.0010,-0.0002]$\\
 &  & 256 $-$ shared & $2.461\ [-0.907,5.877]$ & $-0.5007\ [-0.7461,-0.2496]$\\
 &  & 256 $-$ pos. & $2.460\ [-0.906,5.866]$ & $-0.5001\ [-0.7455,-0.2492]$\\
UCSD & Annual 20 & Pos. $-$ shared & $-0.010\ [-0.057,0.031]$ & $-0.0006\ [-0.0009,-0.0002]$\\
 &  & 256 $-$ shared & $1.551\ [-1.028,4.366]$ & $-0.3819\ [-0.5462,-0.2006]$\\
 &  & 256 $-$ pos. & $1.561\ [-1.008,4.386]$ & $-0.3813\ [-0.5455,-0.2001]$\\
MC-RC2 & Interval 20 & Pos. $-$ shared & $0.008\ [-0.013,0.040]$ & $-0.0001\ [-0.0003,0.0000]$\\
 &  & 256 $-$ shared & $0.995\ [-2.976,5.258]$ & $-0.5872\ [-0.9665,-0.2516]$\\
 &  & 256 $-$ pos. & $0.987\ [-2.990,5.255]$ & $-0.5870\ [-0.9663,-0.2514]$\\
MC-RC2 & Annual 20 & Pos. $-$ shared & $0.011\ [-0.028,0.056]$ & $-0.0007\ [-0.0015,-0.0001]$\\
 &  & 256 $-$ shared & $0.482\ [-1.015,2.352]$ & $-0.1855\ [-0.2943,-0.0913]$\\
 &  & 256 $-$ pos. & $0.471\ [-1.033,2.368]$ & $-0.1848\ [-0.2938,-0.0904]$\\

\hline
\end{tabular*}
\end{table}

We resample the same seeds across endpoints and folds. Adding marginal percentile bounds would discard the pairing. In each draw the divisor is 20, counting repetitions, so the expected resampled variance of a fixed set of probabilities is $19/20$ of its empirical variance. We report uncorrected empirical percentiles and retain the exact decomposition for every draw.
\clearpage\section{Selection stability and case mix}
\begingroup\fontsize{9.45}{10.85}\selectfont
\label{sec:tune}
\subsection{What if the objective changes?}
The 20\% endpoints are the focus of interpretation. Selection still weights all four endpoints equally. As a diagnostic we re-ranked the same inner validation grid using just the two 20\% outcomes across all arms, then separately using all four outcomes for one arm at a time. We also averaged only the MRI and native-blank losses over all four outcomes. This two-arm rule reproduced both the step and penalty choices of the four-arm rule in all six folds (Table~\ref{tab:tuning}). Appendix~\ref{sec:perturbweights} tests agreement under resampling. All choices use inner validation only.

\begin{table}[!ht]
\caption{Gap from the best to second-best shared candidate in thousandths of Brier loss. Other columns show updates/$\gamma$ selected by the alternate objectives. A solitary zero denotes geometry.}
\label{tab:tuning}
\centering\capspace
\fontsize{8.1}{9.7}\selectfont\renewcommand{\arraystretch}{1.16}\setlength{\tabcolsep}{2pt}
\begin{tabular*}{\linewidth}{@{\extracolsep{\fill}}llrrrrrrr@{}}
\hline
Cohort & Fold & Gap & 20\% only & Two arms & Scalar & Fixed & Native & MRI\\\hline
UCSD & 0 & 0.00349 & 16/0 & 0 & 256/0.5 & 256/0.5 & 0 & 0\\
UCSD & 1 & 0.03007 & 256/0.5 & 256/0.5 & 192/0.5 & 128/0.5 & 256/0 & 256/0.5\\
UCSD & 2 & 0.01082 & 0 & 0 & 192/0.5 & 192/0.5 & 0 & 0\\
MC-RC2 & 0 & 0.42412 & 256/0.5 & 256/0.5 & 0 & 256/0.5 & 256/0.5 & 256/0.5\\
MC-RC2 & 1 & 0.00796 & 0 & 0 & 128/0 & 192/0 & 128/0 & 256/0.5\\
MC-RC2 & 2 & 0.40099 & 128/0.5 & 256/0.5 & 32/0 & 32/0 & 256/0.5 & 256/0.5\\

\hline
\end{tabular*}
\end{table}

UCSD fold 0 would move from zero to 16 updates with $\gamma=0$ under the two-outcome objective. MC-RC2 fold 2 would move from 256 to 128 updates. In MC-RC2 fold 1 the shared choice of zero updates won none of the four separate objectives. A compromise can be the minimizer of the average even when each component has a different optimum.

\term{Letting MRI choose.} As a post hoc check, use the MRI column alone to set updates and penalty for all four arms. The three UCSD choices coincide with shared selection and the three MC-RC2 choices with uniform 256. The existing paired results therefore give interval and annualized 20\% gains of 0.002 and 0.149 in UCSD and $-0.525$ and 1.075 in MC-RC2. All four intervals include zero. This still pools outcomes and does not optimize each comparator separately.

\term{Seed stability.} We resampled the 20 seed indices with replacement 10,000 times and recomputed the common choice without changing validation patients. In UCSD fold 1, the sole active fold under shared selection, all 10,000 draws chose 256 steps. Of these, 5,507 chose $\gamma=0.5$ and 4,493 chose $\gamma=0$. Omitting each seed in turn from validation also changed the penalty in 9 of 20 selections. Neither other UCSD fold changed under single-seed omission. This exercise re-ranks training choices only. It cannot establish how an alternative penalty would perform on held-out patients.

In MC-RC2 fold 1, zero was the most frequent choice but recurred in only 29.98\% of draws. Omitting one seed changed the decision in 5 of 20 cases. Folds 0 and 2 retained their settings in 99.23\% and 97.80\% of draws. Our score intervals condition on the original choices.

\begin{table}[!ht]
\caption{Numbers of positive intervals in each test fold. A patient may contribute multiple intervals. The prevalence predictor uses weighted training patients and cannot be inferred by simply dividing these counts.}
\label{tab:events}
\centering\capspace
\fontsize{8.8}{9.8}\selectfont\renewcommand{\arraystretch}{1.16}\setlength{\tabcolsep}{2pt}
\begin{tabular*}{\linewidth}{@{\extracolsep{\fill}}llrrrrr@{}}
\hline
Cohort & Fold & Pairs & Interval 20 & Annual 20 & Interval 10 & Annual 10\\\hline
UCSD & 0 & 42 & 12 & 17 & 18 & 20\\
UCSD & 1 & 36 & 12 & 12 & 16 & 17\\
UCSD & 2 & 37 & 13 & 11 & 16 & 16\\
MC-RC2 & 0 & 29 & 11 & 10 & 13 & 11\\
MC-RC2 & 1 & 31 & 7 & 5 & 12 & 8\\
MC-RC2 & 2 & 22 & 5 & 3 & 6 & 3\\

\hline
\end{tabular*}
\end{table}

At 20\%, all 20 disagreements occurred outside 9--15 months. Five UCSD pairs met only the interval rule and eight only the annualized rule. MC-RC2 contributed six and one, respectively.
\endgroup
\clearpage\section{Influence of individual test folds}
\label{sec:infl}
Let $D_f$ be a contrast in fold $f$ with $n_f$ patients, and $D$ the corresponding cohort estimate. Omitting that fold yields $D_{-f}=(ND-n_fD_f)/(N-n_f)$. Models fitted on overlapping training sets remain fixed. The omission acts only on scoring. Positive values favor MRI.

\begin{table}[!ht]
\caption{UCSD at 20\%. Within-fold gains over the native blank, geometry and prevalence are followed by their counterparts after excluding the indicated fold.}
\label{tab:influence0}
\centering\capspace
\fontsize{8.2}{9.2}\selectfont\renewcommand{\arraystretch}{1.09}\setlength{\tabcolsep}{2pt}
\begin{tabular*}{\linewidth}{@{\extracolsep{\fill}}llrrrrrrr@{}}
\hline
Outcome & Rule & Fold & $H_f$ & $G_f$ & $P_f$ & $H_{-f}$ & $G_{-f}$ & $P_{-f}$\\\hline
Interval 20 & Shared & 0 & $0.000$ & $0.000$ & $-9.457$ & $0.003$ & $-0.812$ & $-12.090$\\
 &  & 1 & $0.006$ & $-1.623$ & $-1.924$ & $0.000$ & $0.000$ & $-15.856$\\
 &  & 2 & $0.000$ & $0.000$ & $-22.255$ & $0.003$ & $-0.812$ & $-5.691$\\
Interval 20 & Positive & 0 & $0.022$ & $-0.009$ & $-9.466$ & $-0.007$ & $-0.870$ & $-12.148$\\
 &  & 1 & $0.006$ & $-1.623$ & $-1.924$ & $0.001$ & $-0.063$ & $-15.919$\\
 &  & 2 & $-0.021$ & $-0.117$ & $-22.372$ & $0.014$ & $-0.816$ & $-5.695$\\
Interval 20 & 256 & 0 & $4.399$ & $4.594$ & $-4.863$ & $0.744$ & $-0.239$ & $-11.517$\\
 &  & 1 & $0.006$ & $-1.623$ & $-1.924$ & $2.941$ & $2.870$ & $-12.987$\\
 &  & 2 & $1.482$ & $1.145$ & $-21.110$ & $2.203$ & $1.485$ & $-3.394$\\
Annual 20 & Shared & 0 & $0.000$ & $0.000$ & $-1.821$ & $0.224$ & $0.029$ & $-5.147$\\
 &  & 1 & $0.448$ & $0.058$ & $2.897$ & $0.000$ & $0.000$ & $-7.506$\\
 &  & 2 & $0.000$ & $0.000$ & $-13.191$ & $0.224$ & $0.029$ & $0.538$\\
Annual 20 & Positive & 0 & $-0.018$ & $0.009$ & $-1.812$ & $0.217$ & $0.001$ & $-5.175$\\
 &  & 1 & $0.448$ & $0.058$ & $2.897$ & $-0.016$ & $-0.023$ & $-7.529$\\
 &  & 2 & $-0.014$ & $-0.056$ & $-13.247$ & $0.215$ & $0.034$ & $0.543$\\
Annual 20 & 256 & 0 & $2.781$ & $2.732$ & $0.911$ & $0.587$ & $0.194$ & $-4.983$\\
 &  & 1 & $0.448$ & $0.058$ & $2.897$ & $1.754$ & $1.530$ & $-5.976$\\
 &  & 2 & $0.726$ & $0.329$ & $-12.862$ & $1.615$ & $1.395$ & $1.904$\\

\hline
\end{tabular*}
\end{table}

\begin{table}[!ht]
\caption{MC-RC2 at 20\%. Within-fold gains over the native blank, geometry and prevalence are followed by their counterparts after excluding the indicated fold.}
\label{tab:influence1}
\centering\capspace
\fontsize{8.2}{9.2}\selectfont\renewcommand{\arraystretch}{1.09}\setlength{\tabcolsep}{2pt}
\begin{tabular*}{\linewidth}{@{\extracolsep{\fill}}llrrrrrrr@{}}
\hline
Outcome & Rule & Fold & $H_f$ & $G_f$ & $P_f$ & $H_{-f}$ & $G_{-f}$ & $P_{-f}$\\\hline
Interval 20 & Shared & 0 & $-2.061$ & $-2.118$ & $-2.252$ & $-0.295$ & $-0.281$ & $9.876$\\
 &  & 1 & $0.000$ & $0.000$ & $5.733$ & $-1.399$ & $-1.417$ & $5.378$\\
 &  & 2 & $-0.617$ & $-0.588$ & $14.396$ & $-1.072$ & $-1.101$ & $1.581$\\
Interval 20 & Positive & 0 & $-2.061$ & $-2.118$ & $-2.252$ & $-0.282$ & $-0.261$ & $9.897$\\
 &  & 1 & $0.024$ & $0.039$ & $5.772$ & $-1.399$ & $-1.417$ & $5.378$\\
 &  & 2 & $-0.617$ & $-0.588$ & $14.396$ & $-1.060$ & $-1.083$ & $1.600$\\
Interval 20 & 256 & 0 & $-2.061$ & $-2.118$ & $-2.252$ & $0.344$ & $0.339$ & $10.496$\\
 &  & 1 & $1.224$ & $1.188$ & $6.922$ & $-1.399$ & $-1.417$ & $5.378$\\
 &  & 2 & $-0.617$ & $-0.588$ & $14.396$ & $-0.484$ & $-0.531$ & $2.151$\\
Annual 20 & Shared & 0 & $0.477$ & $0.506$ & $-13.299$ & $0.949$ & $0.998$ & $6.436$\\
 &  & 1 & $0.000$ & $0.000$ & $7.412$ & $1.168$ & $1.231$ & $-4.741$\\
 &  & 2 & $1.985$ & $2.088$ & $5.372$ & $0.248$ & $0.263$ & $-3.358$\\
Annual 20 & Positive & 0 & $0.477$ & $0.506$ & $-13.299$ & $0.965$ & $1.025$ & $6.462$\\
 &  & 1 & $0.030$ & $0.050$ & $7.462$ & $1.168$ & $1.231$ & $-4.741$\\
 &  & 2 & $1.985$ & $2.088$ & $5.372$ & $0.263$ & $0.287$ & $-3.333$\\
Annual 20 & 256 & 0 & $0.477$ & $0.506$ & $-13.299$ & $1.413$ & $1.452$ & $6.890$\\
 &  & 1 & $0.890$ & $0.869$ & $8.281$ & $1.168$ & $1.231$ & $-4.741$\\
 &  & 2 & $1.985$ & $2.088$ & $5.372$ & $0.675$ & $0.680$ & $-2.940$\\

\hline
\end{tabular*}
\end{table}

\term{Volume alone.} At 256 steps, omitting folds 0, 1 and 2 in turn gave UCSD interval 20\% gains over volume of $-2.000$, $+1.583$ and $+0.979$. The corresponding annualized gains were $+2.663$, $+0.222$ and $+6.804$. MRI had lower observed loss than volume on that annualized outcome in all 20 full-sample runs, yet the paired interval for the mean gain ran from $-4.77$ to $+11.42$. Repeating the fit on one partition does not resolve uncertainty about patients.
\clearpage\section{Fold components and MC-RC2 eligibility}
\label{sec:fv}
\begin{table}[!ht]
\caption{Fold-specific components in thousandths of Brier loss for both 20\% endpoints. $H=E+V$ before rounding. Zero-update folds have identical probabilities across arms and seeds.}
\label{tab:foldvar}
\centering\capspace
\fontsize{8.6}{9.3}\selectfont\renewcommand{\arraystretch}{1.07}\setlength{\tabcolsep}{2pt}
\begin{tabular*}{\linewidth}{@{\extracolsep{\fill}}lllrrrr@{}}
\hline
Cohort & Outcome & Rule & Fold & Ensemble $E$ & Variance $V$ & Total $H$\\\hline
UCSD & Interval 20 & Shared & 0 & $0.000$ & $0.000$ & $0.000$\\
 &  &  & 1 & $0.999$ & $-0.993$ & $0.006$\\
 &  &  & 2 & $0.000$ & $0.000$ & $0.000$\\
 &  & Positive & 0 & $0.024$ & $-0.001$ & $0.022$\\
 &  &  & 1 & $0.999$ & $-0.993$ & $0.006$\\
 &  &  & 2 & $-0.020$ & $-0.001$ & $-0.021$\\
 &  & 256 & 0 & $5.601$ & $-1.202$ & $4.399$\\
 &  &  & 1 & $0.999$ & $-0.993$ & $0.006$\\
 &  &  & 2 & $1.782$ & $-0.300$ & $1.482$\\
UCSD & Annual 20 & Shared & 0 & $0.000$ & $0.000$ & $0.000$\\
 &  &  & 1 & $1.331$ & $-0.883$ & $0.448$\\
 &  &  & 2 & $0.000$ & $0.000$ & $0.000$\\
 &  & Positive & 0 & $-0.017$ & $-0.001$ & $-0.018$\\
 &  &  & 1 & $1.331$ & $-0.883$ & $0.448$\\
 &  &  & 2 & $-0.013$ & $-0.001$ & $-0.014$\\
 &  & 256 & 0 & $3.678$ & $-0.897$ & $2.781$\\
 &  &  & 1 & $1.331$ & $-0.883$ & $0.448$\\
 &  &  & 2 & $0.975$ & $-0.249$ & $0.726$\\
MC-RC2 & Interval 20 & Shared & 0 & $-1.179$ & $-0.881$ & $-2.061$\\
 &  &  & 1 & $0.000$ & $0.000$ & $0.000$\\
 &  &  & 2 & $-0.194$ & $-0.423$ & $-0.617$\\
 &  & Positive & 0 & $-1.179$ & $-0.881$ & $-2.061$\\
 &  &  & 1 & $0.025$ & $0.000$ & $0.024$\\
 &  &  & 2 & $-0.194$ & $-0.423$ & $-0.617$\\
 &  & 256 & 0 & $-1.179$ & $-0.881$ & $-2.061$\\
 &  &  & 1 & $2.986$ & $-1.761$ & $1.224$\\
 &  &  & 2 & $-0.194$ & $-0.423$ & $-0.617$\\
MC-RC2 & Annual 20 & Shared & 0 & $0.710$ & $-0.233$ & $0.477$\\
 &  &  & 1 & $0.000$ & $0.000$ & $0.000$\\
 &  &  & 2 & $2.528$ & $-0.543$ & $1.985$\\
 &  & Positive & 0 & $0.710$ & $-0.233$ & $0.477$\\
 &  &  & 1 & $0.033$ & $-0.002$ & $0.030$\\
 &  &  & 2 & $2.528$ & $-0.543$ & $1.985$\\
 &  & 256 & 0 & $0.710$ & $-0.233$ & $0.477$\\
 &  &  & 1 & $1.446$ & $-0.556$ & $0.890$\\
 &  &  & 2 & $2.528$ & $-0.543$ & $1.985$\\

\hline
\end{tabular*}
\end{table}

\begingroup\fontsize{9}{10.5}\selectfont
Variance is across seeds within each interval. Table~\ref{tab:levels} gives cohort intervals.

\subsection{MC-RC2 eligibility without comparing treatment and scan dates}\label{sec:surveillance}
\raggedright TCIA describes consistent shifts for imaging \cite{mc2}. We could not verify cross-field alignment. We considered all 621 clinical rows, including visits without T1C. At every visit require \texttt{treatment\_plan} to read SURVEILLANCE after trimming and uppercasing. Require blank \texttt{previous\_treatment}, \texttt{No\_residual(Post-surgery)} and \texttt{offset\_treatment\_date} after trimming. A single violation excludes the patient. We parse only imaging dates. Replacing all 60 nonblank treatment entries with early, late or invalid strings preserved eligibility. Filling each of 305 eligible blanks in turn removed only the corresponding patient.

Of 190 patients, 100 passed. Requiring adjacency in both clinical and T1C series left 158 pairs, then grid checks left 153 in 67 people. We reserved 14 people each for test and validation. Five pairs failed initial review and 58 other pairs were reserved. We assigned folds on 90 pairs in 37 patients. Final mask checks left 82 in 36, with 23 interval and 18 annualized events at 20\%. All fitting and tuning used the revised partition. We estimate patient-weighted performance on retained, unreserved adjacent pairs among patients under surveillance throughout the record. Extending this to all surveillance patients requires assumptions about selection by later care, scan availability, grid compatibility and both mask checks, including use of the follow-up image.\par\endgroup
\clearpage\section{Uncertainty across runs and growth definitions}
\label{sec:g}
\subsection{Components by cohort}
\begin{table}[!ht]
\caption{Ensemble contrast and difference of probability variances across seeds, with paired intervals. Compare Table~\ref{tab:changes} for differences across rules.}
\label{tab:levels}
\centering\capspace
\fontsize{8.9}{9.9}\selectfont\renewcommand{\arraystretch}{1.10}\setlength{\tabcolsep}{2pt}
\begin{tabular*}{\linewidth}{@{\extracolsep{\fill}}lllrr@{}}
\hline
Cohort & Outcome & Rule & $E$ [95\% interval] & $V$ [95\% interval]\\\hline
UCSD & Interval 20 & Shared & $0.333\ [-2.397,2.868]$ & $-0.3310\ [-0.4833,-0.1707]$\\
 &  & Positive & $0.334\ [-2.399,2.868]$ & $-0.3317\ [-0.4839,-0.1712]$\\
 &  & 256 & $2.794\ [-1.594,6.970]$ & $-0.8317\ [-1.1293,-0.4813]$\\
UCSD & Annual 20 & Shared & $0.444\ [-1.841,2.625]$ & $-0.2942\ [-0.3961,-0.1586]$\\
 &  & Positive & $0.433\ [-1.843,2.627]$ & $-0.2948\ [-0.3968,-0.1592]$\\
 &  & 256 & $1.995\ [-1.418,5.582]$ & $-0.6761\ [-0.8848,-0.4006]$\\
MC-RC2 & Interval 20 & Shared & $-0.485\ [-4.428,3.264]$ & $-0.4476\ [-0.6728,-0.2304]$\\
 &  & Positive & $-0.477\ [-4.420,3.275]$ & $-0.4477\ [-0.6730,-0.2306]$\\
 &  & 256 & $0.510\ [-4.946,5.986]$ & $-1.0347\ [-1.4313,-0.6143]$\\
MC-RC2 & Annual 20 & Shared & $1.029\ [-2.178,4.571]$ & $-0.2501\ [-0.3876,-0.1207]$\\
 &  & Positive & $1.040\ [-2.176,4.579]$ & $-0.2508\ [-0.3882,-0.1213]$\\
 &  & 256 & $1.511\ [-2.014,5.443]$ & $-0.4356\ [-0.6154,-0.2535]$\\

\hline
\end{tabular*}
\end{table}

\term{Finite seed count.} Let $E^*$ and $V^*$ denote the ensemble and variance contrasts in a paired bootstrap draw and $\operatorname{Avg}_*$ the expectation over draws conditional on the observed predictions. With 20 seeds, $\operatorname{Avg}_*[V^*]=0.95V$ and $\operatorname{Avg}_*[E^*]=E+V/20$. Tables~\ref{tab:changes} and~\ref{tab:levels} give uncorrected percentiles. For UCSD interval 20\% at 256 updates the respective centers are $-0.7901$ and 2.753. The variance penalty still partly offsets the ensemble gain. We interpret component limits descriptively. Each draw satisfies $H^*=E^*+V^*$, so $\operatorname{Avg}_*[H^*]=H$.

\subsection{Does changing the label change the MRI contrast?}
We compare separate fits under shared tuning, pairing patients and seeds in every draw. Totals combine relabeling and refitting. Section~\ref{sec:cross} separates the two operations.

\begin{table}[!ht]
\caption{Differences in shared $H$ in thousandths of Brier loss, with paired 95\% intervals. Annual denotes annualized growth. Interaction subtracts the first row from the second.}
\label{tab:endpoint}
\centering\capspace
\fontsize{9}{10.4}\selectfont\renewcommand{\arraystretch}{1.23}\setlength{\tabcolsep}{2pt}
\begin{tabular*}{\linewidth}{@{\extracolsep{\fill}}lrr@{}}
\hline
Contrast & UCSD & MC-RC2\\\hline
Annual $-$ interval, 20 & $0.147\ [-2.511,2.603]$ & $1.711\ [-1.766,5.601]$\\
Annual $-$ interval, 10 & $-0.901\ [-3.311,1.433]$ & $0.038\ [-7.355,7.774]$\\
Interval, 10 $-$ 20 & $-0.244\ [-2.435,1.789]$ & $3.622\ [-2.740,9.485]$\\
Annual, 10 $-$ 20 & $-1.292\ [-4.398,1.213]$ & $1.949\ [-1.367,5.875]$\\
Interaction & $-1.048\ [-3.758,1.551]$ & $-1.674\ [-8.454,5.413]$\\

\hline
\end{tabular*}
\end{table}

At the 20\% threshold, switching to annualized growth changed 13 labels in UCSD and seven in MC-RC2. In both cohorts the gain was numerically larger for the annualized outcome, but the intervals allow effects in either direction. At 10\%, the MC-RC2 annualized and interval gains differed by only 0.038, even though nine labels changed. Agreement of aggregate scores can conceal different errors on individual intervals.

\term{Threshold sensitivity.} Lowering the threshold increased the MC-RC2 interval estimate by 3.622, while the UCSD change was $-0.244$. These estimates share patients and seeds within each cohort. The last row asks whether annualizing growth changes the MRI contrast more at one cutoff than at the other. Neither interval constrains the interaction tightly enough to recommend a growth definition.

\term{Selection matters.} In zero-update folds, all arms agree and every contrast in Table~\ref{tab:endpoint} vanishes. Larger differences remain possible under other policies. Intervals condition on selection.
\clearpage\section{Historical sensitivity and analysis provenance}
\label{sec:history}
\begingroup\fontsize{9.35}{10.75}\selectfont
\term{Choice of comparator.} Early analyses emphasized the gain over geometry and tuned two arms. We shifted emphasis to the native blank to match in-plane support and added two constant-input corrections to shared tuning. Appendix~\ref{sec:tune} revisits the two-arm objective in the current samples.

\subsection{Why we revised the UCSD population}
After fold assignment we excluded three intervals. Two were flagged for thick starting slices without a documented uniform cutoff. A third lacked a recorded rationale. Those decisions cannot be recovered from the public rules. A list of linked exclusions is unavailable for distribution. We therefore use every screened fitting pair in the primary UCSD analysis. This was a retrospective revision after inspecting results on both populations.

\begin{table}[!ht]
\caption{Historical sensitivity only. Pixel gains $H$ at 20\% in thousandths of Brier loss. The first four rows use 62 UCSD patients, with row 3 giving row 2 minus row 1. Current fits use 63 UCSD and 36 MC-RC2 patients. All MC-RC2 rows use the shared four-outcome rule.}
\label{tab:history}
\centering\capspace
\fontsize{8.1}{9.4}\selectfont\renewcommand{\arraystretch}{1.19}\setlength{\tabcolsep}{2pt}
\begin{tabular*}{\linewidth}{@{\extracolsep{\fill}}lrlll@{}}
\hline
Cohort & Pairs & Analysis & Interval [95\%] & Annualized [95\%]\\\hline
UCSD & 112 & Shared, four outcomes & $-1.195\ [-6.703,3.462]$ & $-2.120\ [-9.292,3.885]$\\
UCSD & 112 & Shared, two 20\% outcomes & $0.733\ [-1.883,3.382]$ & $0.279\ [-2.296,2.761]$\\
UCSD & 112 & Change in shared $H$ & $1.928\ [-0.708,5.661]$ & $2.399\ [-1.416,7.164]$\\
UCSD & 112 & Uniform 256 & $2.448\ [-2.836,7.505]$ & $2.154\ [-2.469,6.949]$\\
UCSD & 115 & Shared, four outcomes & $0.002\ [-2.696,2.554]$ & $0.149\ [-2.128,2.301]$\\
UCSD & 115 & Uniform 256 & $1.962\ [-2.449,6.127]$ & $1.319\ [-2.077,4.868]$\\
MC-RC2 & 99 & Prior fit (46 patients) & $-0.024\ [-0.185,0.083]$ & $-0.022\ [-0.172,0.090]$\\
MC-RC2 & 89 & Frozen (39 patients) & $0.014\ [-0.139,0.113]$ & $0.017\ [-0.105,0.122]$\\
MC-RC2 & 82 & Refit (36 patients) & $-0.933\ [-4.866,2.803]$ & $0.779\ [-2.431,4.266]$\\

\hline
\end{tabular*}
\end{table}

For the earlier UCSD sample, restricting tuning to the two 20\% outcomes changed the fold 1 penalty from 0 to 0.5 at 256 updates. Both point estimates changed sign. The current four-outcome rule itself selects 0.5. The paired changes in row 3 are imprecise.

\term{MC-RC2.} The prior fit assumed comparable treatment and scan dates. The frozen comparison selected surveillance patients at scoring only. The current analysis screens before reservation and recomputes membership, folds, tuning and fits without reusing earlier assignments or models. Differences across rows mix selection, partition and training changes. They cannot establish date alignment or a treatment effect.

\subsection{How results were assembled}
UCSD reused verified matching fits and completed missing controls and checkpoints. MC-RC2 used 3,840 inner and 960 outer training paths from scratch. Per cohort the inner fits gave 23,040 checkpoints. UCSD used 1,600 outer checkpoints and MC-RC2 used 1,280. Rules sharing settings reuse predictions.

\term{Verification.} We recomputed choices, losses, omissions and intervals and checked variance via second moments. In MC-RC2 we independently rebuilt inputs and matched all 24,320 checkpoints to training archives. We verified existing fits without training a second set. The supplement supports refitting both main analyses. Historical rows are available as aggregates only.

\subsection{Recomputing conditional intervals}
For the two main cohorts in \texttt{metrics.py}, \texttt{summarize} calls \texttt{weights} as follows. Per cohort, initialize separate NumPy \texttt{default\_rng} streams for seeds (20261213) and patients (20261210). With the seed stream, call \texttt{rng.multinomial(n, np.ones(n)/n, size=10000)} once for $n=20$ seeds in Section~4 order. With the patient stream, make the same vectorized call for folds 0, 1 and 2 in order, with $n$ their respective patient counts. Within each fold order patients by ascending digest $p$ (Appendix~\ref{sec:repro}). Pair corresponding rows and reuse them for all contrasts. For each draw multiply the patient and seed counts, sum the weighted patient--seed losses and divide by $20N$. Use linear percentile interpolation. 
\endgroup
\clearpage\section{How the two blank networks can update}
\begingroup\fontsize{9.2}{10.5}\selectfont
\label{sec:network}
\subsection{Initialization and the first gradient}
For each CNN run use the listed integer $s$ directly, without a site, fold, split, outcome, arm or penalty offset. Inside \texttt{torch.random.fork\_rng(devices=[])} call
\par\noindent{\fontsize{9}{10}\selectfont\texttt{torch.set\_rng\_state(torch.Generator().manual\_seed(s).get\_state())}}\par
\noindent before CPU float32 initialization. Exit restores the prior state. The accelerated path restores a cached copy of these weights per seed before each run. NumPy controls batches separately. Draw the three convolutions in order, then the hidden layer. For a convolution with $c$ input channels each weight is uniform on $[-1/\sqrt{9c},1/\sqrt{9c}]$. There are no convolutional biases. Normalization uses trainable per-channel scales initialized to one and offsets initialized to zero. The $128$-to-$32$ linear map draws both weights and biases uniformly on $[-1/\sqrt{128},1/\sqrt{128}]$. Its activation is $\operatorname{SiLU}(u)=u\sigma(u)$. The last linear map has one trainable row initialized to zero and a bias fixed at zero.

Both blanks yield zero initial convolutional features, so $h=\operatorname{SiLU}(b)$ for random hidden bias $b$. For batch $\mathcal B$ the initial data gradient of the final row, written as a column, is
\[
 h\,\frac{1}{|\mathcal B|}\sum_{(i,j)\in\mathcal B}
 \frac{M}{n\cdot m_i}\{\sigma(g_{ij})-Y_{ij}\}.
\]
Here $M$ counts fitting intervals, $n$ fitting patients and $m_i$ intervals for patient $i$. Equation~\eqref{eq:shift} holds at the exact full-data optimum. The correction penalty and upstream data gradients vanish initially. The batch gradient can differ from the full score, but agrees across blanks given matched weights and batches. Learned offsets can later interact with crop boundaries and the support mask.

\subsection{Masks, normalization and pooling}
Start each slice with $m=1$ throughout its rectangular crop and $m=0$ in high-edge padding, with unsupported inputs set to zero. Each convolution uses one pixel of zero padding on all sides. The reader requires positive support on every slice. At stride one retain $m$. At stride two replace it by the means of disjoint $2\times2$ blocks from the top left. For preactivations $z$ in one slice and one channel group $C$, define
\[
 \langle z\rangle_m=\frac{\sum_{c\in C,x}m_x z_{cx}}{|C|\sum_x m_x},
 \quad u=z-\langle z\rangle_m,\quad
 a_{cx}=\mathbf1\{m_x>0\}\operatorname{SiLU}\!\left(
 \frac{s_c u_{cx}}{\sqrt{\langle u^2\rangle_m+10^{-5}}}+b_c\right).
\]
Here $x$ indexes spatial locations and $s_c,b_c$ are the affine parameters. Positive fractions weight the moments. The next convolution receives $a$ directly. For each final channel, pool over all slices and locations with weights equal to the original mask's disjoint $4\times4$ means divided by their sum. Concatenate the 64 weighted means and 64 weighted population variances.

\section{Geometry estimation and class checks}
\label{sec:classes}
\subsection{Weighted likelihood on each fitting set}
For $n$ fitting patients, give interval $j$ of patient $i$ weight $w_{ij}=1/(nm_i)$. Let $x$ be the seven logged measurements in Section 3, starting with volume. Within the current fitting set compute $\mu_k=\sum w_{ij}x_{ijk}$ and $s_k^2=\sum w_{ij}(x_{ijk}-\mu_k)^2$. Use $s_k=1$ if $s_k\leq10^{-12}$. Apply the same transformation to evaluation rows. With $g_{ij}=\beta_0+\sum_{k=1}^7\beta_k(x_{ijk}-\mu_k)/s_k$, minimize
\[
 \sum_{ij} w_{ij}\left[\log(1+\exp(g_{ij}))-Y_{ij}g_{ij}\right]
 +\frac12\left(0.01\beta_1^2+\lambda\sum_{k=2}^7\beta_k^2\right).
\]
The volume fit drops terms 2 through 7. The intercept is unpenalized. Each leave-one-patient-out fit recomputes weights and moments on the remaining patients. We minimize mean held-out patient Brier loss across the four outcomes, choosing the larger $\lambda$ on a tie. Newton updates with backtracking stop when the largest absolute gradient is below $10^{-10}$.

Each training interval contributes one inner out-of-fold logit to calibration. The weighted mean residual increases continuously from $-\bar Y_w$ to $1-\bar Y_w$ as the shift increases. Both classes occurred in all 24 outer and 48 inner split--target combinations and all 1,584 patient-omission checks for ridge selection (counted once per split, omission and target before repeating penalties). Thus all calibration roots were finite.
\par\endgroup
\clearpage\section{Reconstructing the analysis population}
\label{sec:reconstruction}
\begingroup\fontsize{8.9}{10.05}\selectfont
\subsection{Ordering visits and recovering folds}
\term{UCSD.} Order 570 scans (191 patients) by suffix. For all 379 adjacent pairs, take integer $d$ directly from the later V1 clinical TSV row (\emph{Days from prior scan}). All were positive. Require \emph{Pre- vs Post-Tx} = Pre and \emph{No residual VS} = No. A nonnegative integer in either \emph{Days between scan and treatment} field excludes the visit. Blanks count as $-1$. Invalid integers halt processing. Exclusions extend to all later visits. Both visits passed for 203 pairs. Unrecorded treatment remains possible. Empty masks halt processing. All 315 masks passed. A legacy check required 5\,mm of clearance around every starting-mask voxel cell both within the starting mask grid and inside a 48\,mm cube aligned to physical axes and centered at the mask centroid. This left 198 candidates. The CNN used native boxes.

\term{MC-RC2.} The \href{https://www.cancerimagingarchive.net/collection/vestibular-schwannoma-mc-rc2/}{TCIA Usage Notes} \cite{mc2} imply $(t_1+b_i)-(t_0+b_i)=t_1-t_0$ for scan dates. We lack unshifted dates. Group clinical rows by \texttt{patient\_id}. Parse the first ten characters of \texttt{offset\_imaging\_date} as an ISO date. For patients passing Appendix~\ref{sec:surveillance}, sort dates and form consecutive triples (patient, earlier day, later day), including visits without T1C. Separately take \texttt{Scan\_Type} = T1C, strip \texttt{\_T1C.nii.gz} from \texttt{file\_name} and split at the last underscore for patient and ISO date. Require identical metadata and directory lists. Duplicate patient-days in either sorted series halt the analysis. Of 190 patients, 186 had T1C and 146 had multiple scans. Intersect the $543-186=357$ consecutive T1C triples with clinical triples by exact equality. Missing links and intervening visits without T1C break a pair. This leaves 158 pairs (\texttt{mc2/anc/rebuild.py}).

Grid checks at both visits left 153 pairs. Match shapes and affine entries (absolute tolerance $10^{-4}$ plus $10^{-5}$ times the absolute mask entry), using sform if available and float64 quaternion conversion otherwise.

\term{Initial mask review.} Flag pairs if either visit has a 26-connected component centered over 15\,mm from the largest component's centroid. This proxy reproduced prior exclusions and was reapplied in MC-RC2. It cannot validate masks. We assigned folds on 115 UCSD pairs (63 patients) and 90 MC-RC2 pairs (37 patients). The three restored pairs already contributed to UCSD annualized 10\% strata. MC-RC2 lost eight more pairs after assignment.

\subsection{From a scan pair to a model input}\label{sec:maskcheck}
Mask volume is the nonzero voxel count times the absolute determinant of the spatial $3\times3$ part of the NIfTI affine. Follow-up data inform screening, labels and UCSD stratification. Only the starting scan supplies model inputs. We take the tight box of nonzero starting-mask voxels, including outer faces.

For UCSD, use the postcontrast image corresponding to the segmentation, including the internal auditory canal sequence when applicable. Identical affines preserve indices. Otherwise solve $A_{\rm image}T=A_{\rm mask}$ in float64. Transform the center by $T$ and the half-widths by its entrywise absolute linear part. For a length-$N$ axis let $l$ and $u$ be the smallest and largest mapped face coordinates, with voxel centers at integer indices. In zero-based indexing retain the half-open slice $[a,b)$,
\[
 a=C(\operatorname{floor}(l+0.5)),\quad b=C(\operatorname{ceil}(u+0.5)),\quad C(x)=\min(N,\max(0,x)).
\]
Accept partial overlap but stop if any $b\le a$. For $l=1.3$, $u=5.7$ and $N=10$, the slice $[1,7)$ contains indices 1 through 6. We use no tolerance. Floating-point error at an exact face can add a voxel.

In MC-RC2 use identical image and mask indices. Require 50 or more positive voxels per mask. Reject pairs if at either visit over 2\% of mask voxels fall at or below the full float32 image's tenth percentile (linear interpolation, background included). This also selects on the follow-up image. Geometry uses column norms of the starting spatial affine for spacing (UCSD image, MC-RC2 mask). Length is spacing times the clipped, unpadded count on each axis, using $b-a$ on the mapped UCSD image grid. Volume always uses the mask grid.

\term{Slices.} Transpose float32 crops from $(x,y,z)$ to $(z,y,x)$. For each crop separately, zero-pad the high end of each in-plane dimension $n$ to $4\lceil n/4\rceil$. Padding is invalid. Depth is unchanged. No flips, interpolation or reorientation.

\term{Checks.} Four of 115 UCSD boxes needed mapping. None exceeded image bounds. All matched an eight-corner calculation (\texttt{anc/preflight.py}). The synthetic test in \texttt{anc/input\_checks.py} shifts a $(4,2,1)$-voxel mask at $(1.1,1,1)$\,mm by 0.75\,mm in $x$ on a unit image grid. Geometry uses $8.8$\,mm$^3$, spacings $(1,1,1)$\,mm and lengths $(6,2,1)$\,mm before padding or log transformation.

\term{Upstream overlap.} MC-RC2 rounds 2 and 3 used 142/79 and 235/132 cohort scans for training/validation (Table~1 in \cite{mcworkflow}). A separate 105-scan test set was held out. Neither TCIA clinical nor imaging table identifies annotation rounds or segmentation training membership. Upstream independence across forecast folds is unknown. The second UCSD reader changes scoring only.
\par\endgroup
\clearpage\section{Reproducibility and research disclosures}
\begingroup\fontsize{8.9}{10.2}\selectfont
\label{sec:repro}
\subsection{Cohort construction and patient folds}
The two \texttt{rebuild.py} files implement UCSD screening and the MC-RC2 all-visits rule (Appendix~\ref{sec:surveillance}), respectively.

We reserved patients by sorting 111 UCSD and 67 MC-RC2 keys. Let $D$ give the lowercase hexadecimal SHA-256 of a compact UTF-8 JSON array without spaces. With site $s$ equal to UCSD or MC2, the key $p$ is $D([\mathrm{dual\_common\_mri\_patient\_v1},s,u])$. Form $u$ by prefixing the source patient ID (without visit suffix) with \emph{ucsd::} or \emph{mcrc2::}. Encode names and IDs as strings. The seed $b=20261016$ and other numbers are integers.

Sort by $D([\mathrm{dual\_common\_mri\_outer\_v1},b,s,p])$. Reserve every fifth key from index zero for testing. Sort remaining keys by $D([\mathrm{dual\_common\_mri\_clinical\_inner\_v1},b,s,0,p])$ and reserve every fourth from zero for validation. All sorts ascend lexicographically with ties broken by $p$. All 73 reserved patients fell outside the three current folds but had appeared in earlier cross-validated evaluations (Appendix~\ref{sec:prior}).

Initial review removed six UCSD and five MC-RC2 pairs overall. The remaining unreserved sets contained 115 pairs in 63 people and 90 pairs in 37 people, respectively.

Using all 115 pairs, group UCSD patients by whether none, some or all of their intervals exceeded 10\% per year. In that order shuffle sorted keys within groups by descending Fisher--Yates. Start one unsigned 32-bit stream at 20261102. For each $j=n-1,\ldots,1$, XOR the state successively with itself shifted left 13, right 17 and left 5 bits, truncating after each update. Swap $j$ with $\lfloor(j+1)x/2^{32}\rfloor$ using the updated state $x$. For MC-RC2 sort by the SHA-256 hex digest of the UTF-8 string \emph{time\_endpoint\_20261106\textbar{}} followed by $p$. Cycle through folds 0, 1, 2 separately per cohort, continuing across UCSD groups.

All assigned UCSD pairs remained in version 1 analyses. The final mask check removed eight MC-RC2 pairs without reallocating the remaining patients.

\subsection{Computation and checks}
We used a GeForce RTX 3080 Laptop GPU with CUDA 13.0 and PyTorch 2.12.1. The float32 replay uses torch.optim.AdamW with foreach, fused, AMSGrad, maximize, capturable and differentiable off. Accelerated training used the same bias-corrected updates in CUDA graphs. Decoupled decay applied to all trainable parameters, including the scalar, biases and normalization terms. The final bias and geometry were frozen. For each split and seed, form one Python list \texttt{key} with four integers in order, 20261210, site (UCSD 0, MC-RC2 1), outer fold (0--2) and seed. In NumPy 2.2.6 call \texttt{rng = np.random.default\_rng(key)} once, then \texttt{rng.choice(M, size=4, replace=False)} at each step. The $M$ fitting pairs retain catalogue order by patient ID then starting scan ID (UCSD) or date (MC-RC2), with duplicate keys rejected. See \texttt{cohort.partitions}.

We preserved the arithmetic of the source runs within each cohort. Both used deterministic cuDNN convolutions with benchmarking off. Convolutional TF32 was allowed for UCSD and disabled for MC-RC2. Matrix multiplication used the highest float32 precision setting. For the main scores, we restarted both random streams for each cohort. Table~\ref{tab:resample} uses joint draws.

\term{Access.} Both collections use CC BY 4.0 \cite{ucsd,mc2}. The v1.11.1 supplement reconstructs folds, trains models and checks ordered archives. Offline rendering uses summaries. Full replay recomputes the reader, selection, ordering and visit checks. Historical overlap requires private records. We omit individual data, predictions and linked identifiers. Source data permit membership reconstruction. A single contributor could reveal a mean forecast difference. We round reader contrasts and omit linked cells, exact projection effects, full matrices and MC-RC2 long-interval scores. Residual inference remains possible. Contact \href{mailto:m.mei@yale.edu}{m.mei@yale.edu}.

\subsection{Research disclosures}
\term{Ethics.} We analyzed de-identified public images, contours and metadata \cite{ucsd,mc2}. There was no recruitment, participant contact, new imaging, intervention or use of personally identifying information.

\term{Funding and competing interests.} The project received no specific funding. The author declares no related competing interests.

\term{Contributions and tools.} May Mei, the sole author, contributed to study design, data preparation, modeling, experiments, analysis and writing. OpenAI Codex assisted with code execution, statistical analysis, verification, literature checks, plots, interpretation and drafting. Additional AI agents reviewed the computations and text.

\endgroup
\clearpage\section{Conditional uncertainty for the sensitivity analyses}
\label{sec:extra}
\begin{table}[!ht]
\caption{Switching from interval to annualized growth under shared selection. Steps follow the order shown. The lower panel compares fit steps at 20\%. All changes in $H$ use paired 95\% limits.}
\label{tab:paths}
\centering\capspace
\fontsize{8.3}{10}\selectfont\renewcommand{\arraystretch}{1.12}\setlength{\tabcolsep}{1pt}
\begin{tabular*}{\linewidth}{@{\extracolsep{\fill}}lrllrr@{}}
\hline
Cohort & \% & Order & Step 1 & Step 2 & Total\\\hline
UCSD & 20 & Label first & $-0.695\ [-2.081,0.093]$ & $0.842\ [-1.841,3.238]$ & $0.147\ [-2.511,2.603]$\\
UCSD & 20 & Fit first & $0.495\ [-2.119,2.849]$ & $-0.347\ [-1.141,0.121]$ & $0.147\ [-2.511,2.603]$\\
MC-RC2 & 20 & Label first & $2.305\ [-0.330,6.497]$ & $-0.593\ [-3.889,2.768]$ & $1.711\ [-1.766,5.601]$\\
MC-RC2 & 20 & Fit first & $1.618\ [-1.454,5.231]$ & $0.094\ [-3.158,2.716]$ & $1.711\ [-1.766,5.601]$\\
MC-RC2 & 10 & Label first & $3.077\ [-4.681,11.272]$ & $-3.039\ [-9.095,3.339]$ & $0.038\ [-7.355,7.774]$\\
MC-RC2 & 10 & Fit first & $-1.390\ [-7.368,5.284]$ & $1.428\ [-3.403,5.690]$ & $0.038\ [-7.355,7.774]$\\

\hline
\end{tabular*}
\par\vspace{5pt}
\begin{tabular*}{\linewidth}{@{\extracolsep{\fill}}lrrr@{}}
\hline
Cohort & Annualized scoring$^{\dagger}$ & Interval scoring$^{\dagger}$ & $D$ [95\% interval]\\\hline
UCSD & $0.842$ & $0.495$ & $0.348\ [-0.217,1.358]$\\
MC-RC2 & $-0.593$ & $1.618$ & $-2.211\ [-6.020,0.177]$\\

\hline
\end{tabular*}
\par\vspace{3pt}
\noindent $^{\dagger}$Both columns replace interval fits with annualized fits. Labels indicate which outcome we score.
\end{table}

For $a$ interval and $b$ annualized, $D=[H(b,b)-H(a,b)]-[H(b,a)-H(a,a)]$. We computed this post hoc contrast within draws. Table~\ref{tab:endpoint} compares thresholds. The steps have no causal interpretation.

At 10\% in MC-RC2, the net change from interval to annualized growth was $+0.038$ under shared selection and $-2.801$ [$-10.504$, 5.153] under 256 updates. The near cancellation depended on the training policy.

\begin{table}[!ht]
\caption{Interval growth above 20\% with frozen predictions under shared selection. The last column subtracts the unmodified gain in the same draw. Counts follow Table~\ref{tab:shift}. For UCSD $+5\%$ (2 / 1), both 95\% intervals included zero. With baseline $H$ known, either estimate could reveal one person's forecast gap by Eq.~\eqref{eq:influence}. Units are thousandths.}
\label{tab:stressci}
\centering\capspace
\fontsize{8.9}{10.5}\selectfont\renewcommand{\arraystretch}{1.22}\setlength{\tabcolsep}{2pt}
\begin{tabular*}{\linewidth}{@{\extracolsep{\fill}}lrrrr@{}}
\hline
Cohort & Shift (\%) & Counts & Shifted $H$ [95\%] & Change in $H$ [95\%]\\\hline
UCSD & $-5$ & 7 / 5 & $-1.464\ [-4.327,1.350]$ & $-1.466\ [-3.636,0.060]$\\
MC-RC2 & $-5$ & 4 / 3 & $0.702\ [-3.356,4.796]$ & $1.634\ [-0.412,5.664]$\\
MC-RC2 & $+5$ & 4 / 2 & $-2.798\ [-7.507,1.403]$ & $-1.865\ [-5.789,0.000]$\\

\hline
\end{tabular*}
\end{table}

\subsection{Why many change intervals must contain zero}
Let $n_f$ be the number of patients in fold $f$ and $k_f$ the number with a changed label in that fold if it had positive updates, zero otherwise. When patients are resampled within folds, the probability of missing all such patients is
\[
   \prod_f(1-k_f/n_f)^{n_f}.
\]
Every such draw has zero change, irrespective of seed weights. For at most three affected patients and $n_f\geq11$, each factor is at least $(1-k_f/11)^{11}$. Their product is at least $(1-\sum_f k_f/11)^{11}\geq(8/11)^{11}\simeq3.01\%$. Thus the central 95\% of the underlying resampling distribution must include zero in at least 13 of the 16 shared scenarios, subject to simulation error in empirical quantiles. In two scenarios the change is exactly zero in every draw.

Of 48 intervals for \emph{changes}, two excluded zero, one under each exploratory rule. A single additional contributor can move a percentile off zero. These correlated results offer little basis for choosing a training policy.

\term{Local checks.} We verified direct losses against factored differences with seed and patient summation reversed. The code rebuilds all eight loss matrices per rule, both paths and both shifts locally. We restrict distributed summaries to limit inference about individual forecasts.
\clearpage\section{Measurement and acquisition checks in the UCSD subset}
\label{sec:readerapp}
\begingroup\fontsize{9.2}{10.7}\selectfont
\term{Matching.} We matched the reference postcontrast series by examination and sequence, checked dimensions and orientation against V2 acquisition data and verified nearest-voxel correspondence in both directions at all grid corners. Each affine displacement component reaches its extrema there. Using the first grid's voxel volume for both masks changed no labels. We measured each native mask once, including 14 scans used at both ends of successive pairs. Volumes use the nonzero count times the absolute determinant of the spatial affine.

\begin{table}[!ht]
\caption{Reader comparison on the same 26 intervals. Counts above the cutoff use each reader's contours at both visits. Lost and gained refer to positive labels relative to the original contours.}
\label{tab:reader-counts}
\centering\capspace
\fontsize{9}{10.5}\selectfont
\begin{tabular*}{\linewidth}{@{\extracolsep{\fill}}lrrrrrr@{}}
\hline
Definition & Cutoff (\%) & Original & Second & Lost & Gained & Disagree\\\hline
Interval & 20 & 10 & 8 & 4 & 2 & 6\\
Annualized & 20 & 9 & 10 & 1 & 2 & 3\\
Interval & 10 & 14 & 15 & 3 & 4 & 7\\
Annualized & 10 & 14 & 15 & 2 & 3 & 5\\

\hline
\end{tabular*}
\end{table}
The clinical field rates change from the prior scan. We counted \emph{Increased} as positive (4/26). The two readers' median absolute volume difference relative to the original was 16.9\% below 200\,mm$^3$ and 3.8\% otherwise, grouping scans by original volume. A small denominator can amplify relative discrepancies \cite{cornelissen}.

\begin{table}[!ht]
\caption{UCSD, 12 patients and 26 intervals, fixed predictions for interval growth above 20\%. First three rows give $H$, then paired changes with conditional 95\% intervals. Lower follow-up uses 95\% of the original follow-up volume. We show only its shared result (Appendix~\ref{sec:location}). The last cell uses two million draws. Its upper limit is near zero. Units are thousandths.}
\label{tab:reader-gain}
\centering\capspace
\fontsize{9}{10.5}\selectfont
\begin{tabular*}{\linewidth}{@{\extracolsep{\fill}}lrr@{}}
\hline
Scoring label or contrast & Shared & Uniform 256\\\hline
Original & $-2.8\ [-8.6,1.5]$ & $-0.5\ [-7.0,5.4]$\\
Second reader & $-8.7\ [-11.8,-5.5]$ & $-6.3\ [-10.7,-1.2]$\\
Report & $-5.3\ [-9.8,0.2]$ & $-4.9\ [-10.7,1.6]$\\
Second minus original & $-5.9\ [-11.0,-1.5]$ & $-5.8\ [-11.0,-1.4]$\\
Lower follow-up minus original & $-5.9\ [-11.0,-1.5]$ & --\\
Report minus original & $-2.5\ [-6.5,1.4]$ & $-4.4 \ [-8.810,+0.010]$\\

\hline
\end{tabular*}
\end{table}

\term{Conditional uncertainty.} We weighted patients equally and intervals equally within patient. We drew patients within folds, then seeds across folds, 50,000 times (NumPy seed 20261217). Pooling patients (seed 1761, same seed draws) gave a shared reader change interval of $[-13.7,0.0]$. Removing pairs within one percentage point of 20\% by either reader left 23 intervals in 11 patients. The change in $H$ stayed negative under both rules.

\term{Simulation precision.} For report minus original at 256 updates the initial upper limit was $-0.051$. In 40 further batches of 50,000 draws (one stream, seed 714903), 22 upper limits reached or exceeded zero. For this contrast alone Table~\ref{tab:reader-gain} and Figure~\ref{fig:reader} use both percentiles of the pooled two million draws. The upper limit ($+0.010$) is too close to zero to interpret its sign.

\term{Spacing.} For each native axis we divided the larger spacing by the smaller using decimal values from the V2 acquisition table. We used a strict $>1.2$ cutoff on the maximum ratio. A boundary case at 1.2 would enter the high group under floating-point affine reconstruction. Across all 115 pairs, original interval 20\% labels disagreed with the report on 21/53 above the cutoff and 11/62 otherwise. Follow-up metadata entered only this retrospective analysis.

In the 26 pairs, median absolute differences in growth were 10.37 and 4.93 percentage points above the cutoff and otherwise. Retaining original subset weights and renormalizing within each group gave a difference in reader disagreement of 19.3 percentage points $[-5.0,41.9]$. We also compared the change in $H$ between spacing groups in each draw, preserving patient overlap. The conditional 95\% intervals included zero under both rules. We withhold precise subgroup score changes because combining them with totals could reveal an individual forecast difference. We did not adjust for multiple comparisons. Field strength changed in 3/12 versus 4/14 pairs. Median starting volumes were 500 versus 1,042\,mm$^3$. Six patients contributed to both groups. These comparisons cannot isolate scanner effects.
\endgroup
\clearpage\section{Why a different set of labels can give the same score change}
\label{sec:location}
\subsection{Where a change in label matters}
Consider the 26 intervals with two sets of contours. For interval growth above 20\%, lowering the original follow-up volume by 5\% changed four labels and raising it changed none. The second contours changed six. Three changes were common to the lower-volume scenario and the second contours. All three were positive-to-negative changes in the fold with updates under shared selection. Every change unique to either scenario occurred where both models returned the same forecast. Thus the products in Eq.~\eqref{eq:influence} agreed for every interval and seed, even though the labels differed. This equality concerns the \emph{change in the paired contrast}. It did not hold under uniform training and does not imply equal individual losses or a full-cohort result.

\subsection{Separating a shift in event frequency from its location}
Let $d=Y_{\mathrm{second}}-Y_{\mathrm{original}}$ and let $g$ here be the MRI probability minus the native-blank probability, averaged over seeds. Within fold $f$, average intervals within each patient and give patients equal weight. Denote this expectation by $E_f$, and let $w_f$ be the fraction of subset patients in that fold. Then
\begin{align}
\Delta H &= M + C, \nonumber\\
M &= 2{,}000\sum_f w_f E_f(d)E_f(g), \qquad
C = 2{,}000\sum_f w_f E_f\{(d-E_f(d))(g-E_f(g))\}.
\label{eq:location}
\end{align}
$M$ is the score change that would arise if the probability gap were constant at its mean within each fold. $C$ captures the additional contribution from where the labels change and in which direction. The covariance uses patient-weighted intervals and retains variation within patients. We recompute the gap and both terms for each of the same 50,000 paired draws as in Appendix~\ref{sec:readerapp}.

\begin{table}[!ht]
\caption{Second contours minus original scoring on frozen forecasts for interval growth above 20\%. All entries are thousandths of Brier loss with pointwise conditional 95\% intervals. Each column is rounded separately. Percentile bounds need not add.}
\label{tab:location}
\centering\capspace
\fontsize{8.8}{10.5}\selectfont
\begin{tabular*}{\linewidth}{@{\extracolsep{\fill}}lrrr@{}}
\hline
Rule & Mean product $M$ & Centered term $C$ & Total $\Delta H$\\\hline
Shared & $-6.0\ [-11.1,-1.7]$ & $0.1\ [-0.9,1.0]$ & $-5.9\ [-11.0,-1.5]$\\
Uniform 256 & $-6.0\ [-11.2,-1.8]$ & $0.3\ [-0.9,1.4]$ & $-5.8\ [-11.0,-1.4]$\\

\hline
\end{tabular*}
\end{table}

In the fold driving the shared change, MRI predicted higher risks on average and second contours yielded fewer positives. That combination accounts for most of the estimated shift. Both intervals for $C$ include zero. The net centered contribution was small and uncertain. Opposite contributions can cancel across flips or folds. $C$ cannot tell whether absolute gaps were larger at disagreements. This descriptive identity cannot identify the more accurate contour or a biological mechanism.

\subsection{Why the interval changes with the sampling rule}
The contributing fold contained four subset patients. Three affected the shared contrast. Drawing within that fold omits all three with probability $(1/4)^4=0.39\%$. Drawing from all 12 patients without fixing fold sizes does so with probability $(9/12)^{12}=3.17\%$. Every such draw has zero change. In the second scheme that probability alone places zero inside the central 95\% of the resampling distribution. Neither scheme refits the model or repeats selection.
\clearpage\section{Sensitivity to validation weights and visit choice}\label{sec:perturbweights}
\begingroup\fontsize{9.35}{10.9}\selectfont
\subsection{Do two objectives agree even when both change their choice?}

We kept all inner fits fixed and repeated selection 10,000 times for each scheme. Both objectives average the four outcomes. The two-arm objective averages only the native blank and MRI. We resampled patients with replacement within each validation fold and reused a patient's weight wherever that fold served for validation. We resampled the 20 seed indices as a block across arms, outcomes, folds and cohorts. We used the same draws for both objectives and left the other weights uniform when varying only one source. No outer test loss entered these choices.

\begin{table}[!ht]
\caption{Percentage of draws satisfying each criterion in \emph{all six folds} at once. Agreement compares two arms with four on the same draw. Retention compares four arms with their original choices. A zero-step choice has no correction penalty.}
\label{tab:resample}
\centering\capspace
\fontsize{8.7}{10}\selectfont\renewcommand{\arraystretch}{1.18}
\begin{tabular*}{\linewidth}{@{\extracolsep{\fill}}lrrr@{}}
\hline
 & \multicolumn{2}{c}{Agreement between objectives} & Retention\\
\cline{2-3}
Resampled & Steps and penalty & Update or stop at zero & Steps and penalty\\ \hline
Seeds & 76.10\% & 85.19\% & 8.11\%\\
Validation patients & 75.98\% & 88.66\% & 2.64\%\\
Patients and seeds & 72.41\% & 90.05\% & 0.75\%\\

\hline
\end{tabular*}
\end{table}

When both weights varied, exact agreement ranged from 88.76\% to 99.42\% per fold. Both objectives often changed settings together. In UCSD fold 1 they agreed in 99.42\% of draws, but the four-arm choice retained its original setting in 47.17\%. Requiring all six settings to persist is much stricter than checking a single fold. The 0.75\% in Table~\ref{tab:resample} describes this joint event. It cannot predict stability under retraining.

Using only the two 20\% outcomes with the original weights also changed the comparison. In MC-RC2 fold 1 the four-arm objective selected zero and the two-arm objective selected 64 steps with $\gamma=0.5$. They agreed in the other five folds. We did not estimate the test performance of this alternative policy.

\subsection{Which eligible pair represents a patient?}
We froze the original forecasts and scored either the earliest or the latest retained pair per patient. Of 63 UCSD and 36 MC-RC2 patients, 34 and 25 respectively contributed multiple pairs. For all others the first and last pairs were identical. All patients kept equal weight.

\begin{table}[!ht]
\caption{Exploratory $H$ for interval growth above 20\%, in thousandths of Brier loss. Positive $H$ favors MRI over the native blank. Pointwise 95\% intervals use 10,000 paired patient and seed draws. The last column compares visits within each draw. Table~\ref{tab:focus} averages all eligible intervals within patient.}
\label{tab:visits}
\centering\capspace
\fontsize{8.1}{9.6}\selectfont\renewcommand{\arraystretch}{1.16}\setlength{\tabcolsep}{1.5pt}
\begin{tabular*}{\linewidth}{@{\extracolsep{\fill}}llrrr@{}}
\hline
Cohort & Rule & First eligible & Last eligible & Last minus first\\\hline
UCSD & Shared & $-1.658\ [-5.492,1.774]$ & $-0.191\ [-4.951,4.338]$ & $1.467\ [-3.649,7.793]$\\
 & 256 & $-1.970\ [-7.533,3.173]$ & $3.248\ [-2.982,9.541]$ & $5.218\ [-1.091,12.885]$\\
MC-RC2 & Shared & $-2.197\ [-11.298,6.189]$ & $3.648\ [-1.001,8.769]$ & $5.845\ [-2.763,16.603]$\\
 & 256 & $-5.355\ [-16.534,5.058]$ & $6.127\ [0.338,12.788]$ & $11.482\ [1.381,23.651]$\\

\hline
\end{tabular*}
\end{table}

In MC-RC2, median follow-up increased from 477 to 728 days between these evaluations. In UCSD it increased from 357 to 371 days, with 19 then 22 positives among 63 patients. The largest change occurred at 256 steps in MC-RC2. Visit timing, starting scans and outcomes all changed. The last eligible pair depends on when observation ended. This comparison cannot establish that MRI becomes more useful over time.

\term{Scope and computation.} Both diagnostics followed inspection of earlier results and use the original folds. There was no multiplicity adjustment. For Table~\ref{tab:resample}, use NumPy multinomial draws with patient seed 20261218 (UCSD then MC-RC2, folds 0--2) and 20261213 for seed indices. Table~\ref{tab:visits} reuses the main analysis draws. The supplement checks the ordering of the validation and prediction arrays before reweighting.
\par\endgroup
\clearpage\section{Who enters the comparison, and are the risks ordered?}
\label{sec:orderchecks}
\begingroup\fontsize{9.35}{10.95}\selectfont
\subsection{A treatment-free interval and a treatment-free record}

UCSD admits pretreatment pairs even if treatment follows. MC-RC2 requires surveillance throughout the record. Growth prompting intervention could remove a patient from the second design. This future information is unavailable at the first visit.

With UCSD fits and choices fixed, we required both treatment fields to read \emph{None} and status \emph{Pre} at every V2 visit, including visits outside the scored pairs. We excluded 11 patients with 16 intervals. All 52 retained patients kept all their eligible pairs.

\begin{table}[!ht]
\caption{UCSD shared $H$ at 20\%, in thousandths of Brier loss. The paired change is restricted minus all. The last column gives a second 95\% interval for that change, fixing retained counts within folds.}
\label{tab:population}
\centering\capspace
\fontsize{7.6}{9.6}\selectfont\renewcommand{\arraystretch}{1.2}\setlength{\tabcolsep}{0.75pt}
\begin{tabular*}{\linewidth}{@{\extracolsep{\fill}}lrrrr@{}}
\hline
Outcome & All (63 people, 115 pairs) & Restricted (52 people, 99 pairs) & Paired change & Fixed counts\\\hline
Interval & $0.002\ [-2.696,2.554]$ & $-1.090\ [-3.961,1.388]$ & $-1.092\ [-2.706,0.028]$ & $[-2.356,-0.021]$\\
Annualized & $0.149\ [-2.128,2.301]$ & $-0.747\ [-3.323,1.535]$ & $-0.897\ [-2.277,-0.015]$ & $[-1.962,-0.077]$\\

\hline
\end{tabular*}
\end{table}

For each paired change we drew patients within the original folds and reused the same patient and seed weights for both groups, renormalizing the retained weights. We then repeated this analysis sampling retained and excluded patients separately within folds. Both schemes used one million draws. Differences use unrounded losses.

Both point estimates changed sign near zero. For interval growth, the upper limit changed sign with the sampling scheme. For annualized growth it stayed just below zero. These comparisons isolate changes in who is scored. They cannot identify a treatment effect, reproduce MC-RC2 eligibility or predict results after refitting.

\subsection{Nested events can have inconsistent forecasts}

Within either definition, growth above 20\% implies growth above 10\%. All observed labels respected this implication. Separate logistic and neural fits can still give $p_{20}>p_{10}$. We first counted violations after averaging probabilities across seeds for each interval. Even geometry alone showed violations.

\begin{table}[!ht]
\caption{Intervals with reversed risks under shared tuning. Denominators are 115 for UCSD and 82 for MC-RC2. Geometry has no initialization seed. Counts describe the mean forecast.}
\label{tab:nested}
\centering\capspace
\fontsize{8.7}{10}\selectfont\renewcommand{\arraystretch}{1.15}
\begin{tabular*}{\linewidth}{@{\extracolsep{\fill}}llrrr@{}}
\hline
Cohort & Definition & Geometry & Native blank & MRI\\\hline
UCSD & Interval & 18 & 17 & 17\\
UCSD & Annualized & 0 & 0 & 0\\
MC-RC2 & Interval & 1 & 1 & 1\\
MC-RC2 & Annualized & 4 & 4 & 4\\

\hline
\end{tabular*}
\end{table}

For a separate score check we projected probabilities \emph{before} averaging losses. Within each interval, seed, arm (native blank or MRI) and definition we set both risks to their arithmetic mean whenever their order was reversed. Other pairs stayed unchanged. This is the closest ordered pair in squared distance and uses no outcome. It cannot increase the sum of the two Brier losses for nested labels. Neither the loss at one threshold nor the difference between arms has that guarantee.

For both cohorts and both 20\% definitions, shared $H$ changed by less than 0.1 in magnitude and every projected interval included zero. One comparison changed through a single patient. We omit exact projected scores to prevent subtraction from Table~\ref{tab:focus}. We impose no ordering between interval and annualized risks.

\term{Scope.} Group-specific intervals and projection checks use 10,000 draws as in Section~4. The paired changes use more draws on the same patients. All checks are post hoc, with pointwise intervals and no multiplicity adjustment.
\par\endgroup
\clearpage\section{Separating visit effects and tracing earlier evaluations}
\begingroup\fontsize{9.35}{11}\selectfont
\subsection{What changed between the first and last eligible intervals?}

A later pair brings both a different starting scan and a different growth measurement. To separate their contributions to Table~\ref{tab:visits}, we paired each patient's first ($F$) and last ($L$) eligible intervals. We used interval growth above 20\% at 256 updates. Write $h_{ab}$ for $H$ calculated using both arms' predictions from pair $a$ and the outcome from pair $b$ in the same patient. We average the single-seed losses over seeds and patients. A patient with one pair contributes zero change.

Only $h_{FF}$ and $h_{LL}$ score forecasts against their intended outcomes. The other two combinations are algebraic devices. Switching outcomes first attributes $h_{FL}-h_{FF}$ to labels, while switching them last attributes $h_{LL}-h_{LF}$. Averaging the two orders gives an exact sum in every paired draw,
\begin{equation}
\underbrace{h_{LL}-h_{FF}}_{\text{total change}} =
\underbrace{\tfrac12[(h_{FL}-h_{FF})+(h_{LL}-h_{LF})]}_{\text{change labels at fixed forecasts}}+
\underbrace{\tfrac12[(h_{LF}-h_{FF})+(h_{LL}-h_{FL})]}_{\text{change forecasts at fixed labels}} .
\label{eq:visitparts}
\end{equation}

\begin{table}[!ht]
\caption{Last minus first $H$ at 256 updates, in thousandths of Brier loss. The two components use the same 10,000 paired draws as Table~\ref{tab:visits}. Pointwise 95\% limits need not add.}
\label{tab:visitparts}
\centering\capspace
\fontsize{8.1}{9.6}\selectfont\renewcommand{\arraystretch}{1.18}\setlength{\tabcolsep}{1pt}
\begin{tabular*}{\linewidth}{@{\extracolsep{\fill}}lrrr@{}}
\hline
Cohort & Labels & Forecasts & Total\\\hline
UCSD & $4.109\ [-1.782,11.029]$ & $1.109\ [-0.905,3.659]$ & $5.218\ [-1.091,12.885]$\\
MC-RC2 & $7.530\ [-1.994,19.050]$ & $3.952\ [-0.441,9.850]$ & $11.482\ [1.381,23.651]$\\

\hline
\end{tabular*}
\end{table}

The label term was numerically larger in both cohorts. By Eq.~\ref{eq:influence} it depends on which outcomes change and how far apart the two models' forecasts are for those patients. A change in prevalence alone cannot determine this term. In MC-RC2 the conditional interval for the total excluded zero, while each component interval included zero. We cannot attribute the total to more informative late scans. The two orders need not agree, and their average splits the interaction equally by convention. This exploratory calculation followed inspection of the visit results.

\subsection{Earlier use of reserved patients}\label{sec:prior}
We matched the candidate list at reservation, before component screening, to earlier records by cohort, patient and ordered examination pair. For two earlier five-fold partitions (20261016 and 20261017), we checked coverage for the original image model at seed 100. We verified ordered row indices and probabilities against the stored prediction digests and earlier fit logs without rescoring reserved patients.

The earlier evaluations included all 198 current UCSD candidate pairs and all 153 current MC-RC2 candidate pairs. The earlier MC-RC2 population had 181 pairs. All 23 test and 22 validation reserves in UCSD and all 14 test and 14 validation reserves in MC-RC2 had therefore contributed to past evaluation. The same historical evaluations also covered all 197 intervals in the 99 patients scored here.

Reservation kept those patients out of the present fits and scores. It could not undo earlier use in project development. This overlap documents earlier evaluation. It cannot quantify optimism or show that any current outer test labels entered the corresponding fits. A confirmatory assessment would require new patients. The supplement includes an audit script. Independent verification of historical membership requires the earlier private records.
\par\endgroup
\clearpage\begingroup
\fontsize{9.6}{11.6}\selectfont

\endgroup

\end{document}